\documentclass{article}
\usepackage{iclr2027_conference,times}

\usepackage{amsmath,amsfonts,bm}

\def\eqref#1{equation~\ref{#1}}

\def\1{\bm{1}}

\DeclareMathAlphabet{\mathsfit}{\encodingdefault}{\sfdefault}{m}{sl}
\SetMathAlphabet{\mathsfit}{bold}{\encodingdefault}{\sfdefault}{bx}{n}

\usepackage{hyperref}
\usepackage{url}
\usepackage{graphicx}
\usepackage{booktabs}
\usepackage{xcolor}
\usepackage{amsmath}
\usepackage{enumitem}
\usepackage{wrapfig}
\usepackage{pifont}
\usepackage{multirow}
\usepackage{soul}
\usepackage{bbm}
\usepackage{float}
\usepackage{placeins}

\definecolor{darkgreen}{RGB}{0,100,0}
\definecolor{darkred}{RGB}{160,0,0}
\definecolor{hlyellow}{RGB}{255,241,118}
\definecolor{tagcolor}{RGB}{0,90,140}
\newcommand{\hi}[1]{{\sethlcolor{hlyellow}\hl{#1}}}
\newcommand{\xtag}[1]{\textcolor{tagcolor}{\texttt{<#1>}}}
\newcommand{\rollrule}{\par\noindent\textcolor{gray}{\rule{\linewidth}{0.4pt}}\par}

\title{Decoupling Medical LLM Reasoning with AgentTool Reinforcement Learning}

\author{Zehan Qi, Xiaoyu Fan, Wei Xu\textsuperscript{\textdagger}\\
{\normalfont Tsinghua University}\\
{\normalfont\ttfamily qzh23@mails.tsinghua.edu.cn}\\
{\normalfont\textsuperscript{\textdagger} Corresponding author}}

\iclrfinalcopy
\hypersetup{
  hidelinks,
  pdftitle={Decoupling Medical LLM Reasoning with AgentTool Reinforcement Learning},
  pdfauthor={Zehan Qi, Xiaoyu Fan, Wei Xu}
}
\begin{document}

\maketitle
\fancyhead{}
\renewcommand{\headrulewidth}{0pt}

\begin{abstract}
Large language models (LLMs) have achieved strong performance on medical question answering, yet single-number accuracy obscures \emph{where} they fail. We introduce a diagnostic framework that decomposes static medical QA into three complementary, operationally measured abilities: \textbf{Knowledge}, recognition of question-relevant facts; \textbf{Recall}, spontaneous retrieval of those facts; and \textbf{Inference}, answering when relevant knowledge is provided. We instantiate this framework on MedQA, MedMCQA, and MMLU-Med. Across six LLMs, recall tracks downstream accuracy most consistently, whereas recognized knowledge has a weaker and sometimes negative association with correctness. A within-question intervention further shows that higher-scoring model-generated recall improves answer accuracy by 2.4--6.5 points over lower-scoring recall under matched knowledge-point counts. Standard GRPO, meanwhile, improves mainly medium- and high-recall questions in our setting. Motivated by these findings, we propose \textbf{AgentTool RL}, which makes parametric recall an on-demand tool running in an isolated context. Reasoning and recall trajectories receive separate group-wise objectives, using final-answer correctness and length-regularized recall coverage, respectively. AgentTool RL increases mean measured recall after training and improves five-benchmark average accuracy over standard GRPO from $66.2$\% to $69.2$\% on Qwen3-8B and from $71.4$\% to $73.8$\% on Qwen3.5-9B. Matched-SFT and same-context controls support the contribution of recall-specific optimization and adaptive execution.
\end{abstract}

\section{Introduction}
\label{sec:introduction}

Large language models (LLMs) have made substantial progress on medical question answering~\citep{singhal2023large,chen2024huatuogpt,singhal2025toward}, with leading systems approaching expert-level performance on standardized exams such as the USMLE. Yet high benchmark accuracy provides limited insight into \emph{how} these models reason about medicine or \emph{where} they fail. Existing medical QA benchmarks~\citep{jin2021disease,hendrycks2021measuring,pal2022medmcqa} typically report a single end-to-end accuracy number, which conflates missing knowledge, failed parametric recall, and flawed reasoning.

This limitation matters for training. Recent progress in LLM reasoning has largely relied on reinforcement learning (RL) with verifiable rewards~\citep{shao2024deepseekmath,zheng2025groupsequencepolicyoptimization,lightman2024lets}, which optimizes answer correctness through a scalar reward signal. Such methods implicitly assume that different failure modes can be improved through the same end-to-end objective. Whether this assumption holds in medical reasoning, where factual knowledge, recall, and inference are tightly intertwined, remains unclear.

\begin{figure}[t]
\begin{center}
\includegraphics[width=\linewidth]{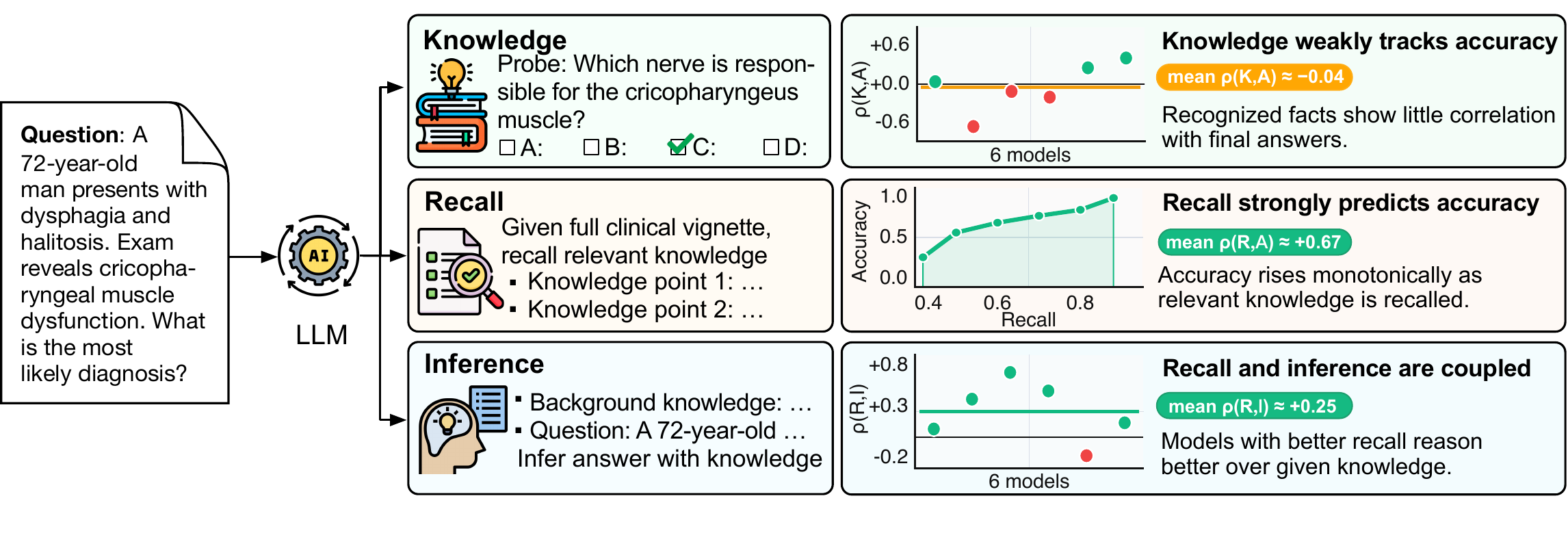}
\end{center}
\vspace{-8mm}
\caption{Overview of our diagnostic framework and empirical analysis. The left side illustrates the decomposition of medical reasoning into Knowledge, Recall, and Inference probes, while the right panel shows their correlations with downstream accuracy on MedQA. Here $\rho$ denotes Spearman's rank correlation coefficient computed over binned evaluation results.}
\label{fig:teaser}
\vspace{-4mm}
\end{figure}

We argue that improving medical LLMs requires decomposing medical reasoning into separately measurable abilities. Illness script theory distinguishes stored clinical knowledge, its activation by a case, and the subsequent diagnostic interpretation~\citep{charlin2000scripts,charlin2007scripts,schmidt2007expertise}. Motivated by this distinction, we introduce three operational meta-abilities: \textbf{Knowledge} ($K$), recognition of question-relevant medical facts; \textbf{Recall} ($R$), spontaneous retrieval of those facts given the question; and \textbf{Inference} ($I$), answering when relevant knowledge is provided. We measure these abilities using factual probes, open-ended recall, and knowledge-conditioned answering, respectively, and instantiate the framework on MedQA~\citep{jin2021disease}, MedMCQA~\citep{pal2022medmcqa}, and MMLU-Med~\citep{hendrycks2021measuring}. This is an actionable decomposition for static medical QA, not an exhaustive account of clinical reasoning. Figure~\ref{fig:teaser} summarizes the framework and main findings.

\textbf{What the decomposition reveals.}
Evaluating six representative LLMs, including general-purpose and medical-specialized models, suggests that LLMs often fail not because the relevant knowledge is entirely absent under recognition probes, but because it is not reliably activated in the question context. This is reflected in the weak and sometimes negative correlation between recognized knowledge and accuracy, contrasted with the consistently positive and usually strong recall--accuracy association. We further test the downstream relevance of this recall--accuracy relationship with a within-question intervention: on the same questions and with matched numbers of knowledge points, higher-scoring model-generated recall yields 2.4--6.5 percentage points higher answer accuracy than lower-scoring recall. Moreover, recall and inference are positively coupled, indicating that poor recall often co-occurs with weaker knowledge-conditioned reasoning. Standard GRPO-based RL, meanwhile, yields limited gains on low-recall questions in our setting.

\textbf{AgentTool RL for decoupled medical reasoning.}
Motivated by this diagnosis, we propose AgentTool RL, which exposes parametric knowledge recall as an explicit AgentTool that the model can invoke on demand. The tool runs in an isolated context and returns recalled knowledge for subsequent reasoning, separating recall generation from answer inference. The methodological contribution is capability-specific credit assignment and adaptive execution within a single QA task: recall trajectories receive a length-regularized coverage reward that trains \emph{how} to recall, while final-answer rewards on reasoning trajectories train \emph{when} to invoke the tool and how to use its result. We optimize the two trajectory types with separate group-wise advantages under GRPO. Across in-domain and out-of-distribution medical QA benchmarks, AgentTool RL improves over standard GRPO by up to $+3.8$ accuracy points per dataset and yields more consistent gains across recall regimes.

\textbf{Contributions.}
We make four contributions:
\begin{itemize}[leftmargin=*]
\item We propose a \textbf{diagnostic evaluation framework} that decomposes medical LLM reasoning into Knowledge, Recall, and Inference, enabling fine-grained failure analysis.
\item We provide an \textbf{empirical analysis across six LLMs} showing that, under this diagnostic protocol, recall is the measured ability most consistently associated with downstream accuracy. A within-question recall intervention and the limited low-recall gains from standard RL further motivate targeting recall.
\item We introduce \textbf{AgentTool RL}, which assigns separate rewards and group-wise advantages to isolated recall and final-answer trajectories so one policy learns how to recall relevant knowledge and when to invoke recall.
\item We \textbf{evaluate AgentTool RL} on in-domain and out-of-distribution medical QA benchmarks, where it outperforms standard GRPO on every dataset (average accuracy $66.2\rightarrow69.2$ on Qwen3-8B and $71.4\rightarrow73.8$ on Qwen3.5-9B). Matched SFT and same-context controls, direct recall measurements, and efficiency results clarify the sources and costs of these gains.
\end{itemize}

\FloatBarrier

\section{Diagnostic Benchmark for Medical Reasoning}
\label{sec:benchmark}

Medical reasoning in LLMs involves multiple interacting abilities. A model may fail a clinical question not because it lacks the relevant knowledge, but because it fails to retrieve it when needed, or cannot synthesize it into a correct answer. Existing medical QA benchmarks conflate these into a single accuracy metric, making it hard to diagnose \emph{where} and \emph{why} a model fails.
To address this, we propose a diagnostic framework that decomposes medical reasoning into three meta-abilities---\textbf{Knowledge}, \textbf{Recall}, and \textbf{Inference}---with evaluation protocols built on three widely-adopted datasets: MedQA, MedMCQA, and MMLU-Med. We also report standard downstream accuracy ($A$). We do not claim these abilities are strictly orthogonal or exhaustive---in practice they share representations and partially co-vary, and interactive clinical care additionally requires capabilities such as safety---but operationalizing them as separately measurable quantities lets us localize failures in static QA and design targeted interventions.

\subsection{Knowledge Evaluation}
\label{sec:knowledge-eval}

The knowledge metric measures whether a model has \emph{internalized} the factual knowledge required to answer a given question, independent of whether it can recall or apply the knowledge. For each question $q$, we construct a structured reference knowledge set using GPT-5-mini, asking for core pathological knowledge, competing hypotheses, discriminative cues, and common pitfalls or confounders. Since this reference set is model-generated, we apply quality control. Specifically, we sample two independent GPT-5-mini responses per question and regard a question as mastered only if both responses answer it correctly, yielding mastery rates of 95.0\% on MedQA, 80.9\% on MedMCQA, and 89.6\% on MMLU-Med. For non-mastered questions, we provide the correct option and a brief explanation as correction guidance, then regenerate the knowledge points.

To measure whether a model recognizes these knowledge points, we generate three multiple-choice probes for each knowledge point. Each probe targets a single atomic fact and is designed for direct recognition rather than multi-step reasoning. For a question $q$ with knowledge points $\{k_1,\ldots,k_n\}$, the knowledge score $K(q)$ is the average probe accuracy:
\begin{equation}
K(q) = \frac{1}{3n} \sum_{i=1}^{n} \sum_{j=1}^{3} \mathbbm{1}[\text{model answers } \text{MCQ}_{i,j} \text{ correctly}].
\label{eq:knowledge}
\end{equation}
Thus, $K(q)$ measures whether the model can recognize the reference knowledge under controlled MCQ probes, as a practical proxy for parametric knowledge possession.

\textbf{Validating the gold knowledge set.} To reduce circularity from a single model family, we judge gold knowledge with Claude-4-5-sonnet rather than GPT-5-mini. The judge labels every gold point for medical correctness and relevance, covering the full pool, and finds 94.8\% both correct and relevant. We then calibrate the judge against a medically-trained annotator on 150 stratified questions (50 per dataset), with Cohen's $\kappa=0.87$.

\subsection{Recall Evaluation}
\label{sec:recall-eval}

The recall metric measures whether, given a question, the model can spontaneously \emph{recall} the reference knowledge from its parameters, regardless of whether it can subsequently use that knowledge to derive the correct answer. For each question $q$, we use a recall-specific prompt that asks the model to enumerate the knowledge points relevant to the question. We do not provide answer options, so the model must perform open-ended parametric recall rather than selecting among visible alternatives.

Let $\mathcal{K}_{\text{gold}} = \{k_1^g, \ldots, k_n^g\}$ denote the gold knowledge points associated with question $q$, and let $\mathcal{K}_{\text{pred}} = \{k_1^p, \ldots, k_m^p\}$ denote the knowledge points produced by the model. We embed all knowledge points using BAAI/BGE-M3~\citep{chen2024bge} and compute the recall score as
\begin{equation}
R(q) = \frac{1}{n} \sum_{i=1}^{n} \max_{j \in \{1,\ldots,m\}} \cos\big(\mathbf{e}(k_i^g), \mathbf{e}(k_j^p)\big),
\label{eq:recall}
\end{equation}
where $\mathbf{e}(\cdot)$ is the embedding function and $\cos(\cdot,\cdot)$ is cosine similarity. Each gold knowledge point is matched to the most similar model-generated point, and $R(q)$ averages these best-match similarities. This is a coverage-oriented measure: it captures whether the model surfaces the reference concepts, but cannot reliably distinguish correct statements from semantically similar factual errors or directly penalize additional irrelevant points. The point-count penalty in the training reward limits enumeration but does not guarantee factuality. Appendix~\ref{app:recall-convergent} synthesizes the evidence for this metric's practical validity and explains our choice of embedding scoring; Sections~\ref{sec:correlation-findings} and~\ref{sec:recall-intervention} test its relationship with downstream accuracy, and Section~\ref{sec:exp-analysis} examines its behavior after training.

\subsection{Inference Evaluation}
\label{sec:inference-eval}

The inference metric measures whether a model can answer the original question \emph{given} the reference knowledge, thereby isolating knowledge use from parametric recall. We prepend the full knowledge set from Section~\ref{sec:knowledge-eval}, including correct-path knowledge, competing hypotheses, discriminative cues, and confounders. Category labels are removed and the points are shuffled to avoid revealing the answer directly. The model is thus given a heterogeneous mix of correct-path and deliberately distracting knowledge, and must itself \emph{select, weigh, and discriminate} which facts are decisive.

The inference score $I(q)$ is the accuracy on the original multiple-choice question under this shuffled knowledge context:
\begin{equation}
I(q) = \mathbbm{1}[\text{model answers } q \text{ correctly} \mid \text{shuffled knowledge context}].
\label{eq:inference}
\end{equation}
Thus, $I(q)$ serves as a controlled measure of knowledge-conditioned reasoning, with the recall step factored out by construction.

\FloatBarrier

\section{Empirical Analysis}
\label{sec:analysis}

Using the diagnostic benchmark described in Section~\ref{sec:benchmark}, we evaluate six models spanning different scales, architectures, and training paradigms: Qwen2.5-7B-Instruct, Qwen2.5-14B-Instruct, Qwen3-8B, Qwen3-14B, HuatuoGPT-o1-8B~\citep{chen2024huatuogpt}, and MedGemma1.5-4B~\citep{sellergren2026medgemma}. We examine the interplay among the three meta-abilities---Knowledge ($K$), Recall ($R$), and Inference ($I$)---and their relationships with downstream accuracy ($A$). We then test the downstream relevance of measured recall within the same questions and ask whether standard RL improves accuracy in the low-recall regime.

\subsection{Correlation Analysis}
\label{sec:correlation-findings}

Table~\ref{tab:correlation} reports the Spearman correlations among $K$, $R$, $I$, and $A$. For each correlation $\rho_{X,Y}$, we sort questions by $X$, partition them into 40 equal-frequency bins, average $X$ and $Y$ within each bin, and compute Spearman’s $\rho$ over the resulting bin-level pairs. We use this procedure throughout our diagnostic correlation analyses. The main table includes only the correlations central to our discussion; additional results include the knowledge-provision counterfactual (Appendix~\ref{app:counterfactual}), full correlation results (Appendix~\ref{app:inference-correlation}), item-level score statistics (Appendix~\ref{app:kri-descriptive}), and sensitivity to the number of bins (Appendix~\ref{app:bins}).

\begin{table}[H]
\vspace{-3mm}
\caption{Spearman correlation coefficients among Knowledge ($K$), Recall ($R$), Inference ($I$), and downstream Accuracy ($A$), computed over 40 equal-frequency bins on each benchmark. Bold marks $|\rho|\geq 0.50$; \textcolor{darkgreen}{green}/\textcolor{darkred}{red} additionally encode the sign for color readers.}
\label{tab:correlation}
\begin{center}
\footnotesize
\setlength{\tabcolsep}{2.5pt}
\begin{tabular}{l cccc cccc cccc}
\toprule
& \multicolumn{4}{c}{\textbf{MedQA}} & \multicolumn{4}{c}{\textbf{MedMCQA}} & \multicolumn{4}{c}{\textbf{MMLU-Med}} \\
\cmidrule(lr){2-5} \cmidrule(lr){6-9} \cmidrule(lr){10-13}
\textbf{Model} & $\rho_{K,A}$ & $\rho_{K,R}$ & $\rho_{R,A}$ & $\rho_{R,I}$ & $\rho_{K,A}$ & $\rho_{K,R}$ & $\rho_{R,A}$ & $\rho_{R,I}$ & $\rho_{K,A}$ & $\rho_{K,R}$ & $\rho_{R,A}$ & $\rho_{R,I}$ \\
\midrule
Qwen2.5-7B   & $0.03$ & $0.34$ & \textcolor{darkgreen}{$\mathbf{0.89}$} & $0.08$ & $0.44$ & $-0.46$ & \textcolor{darkgreen}{$\mathbf{0.64}$} & $0.36$ & $0.07$ & $-0.29$ & \textcolor{darkgreen}{$\mathbf{0.79}$} & \textcolor{darkgreen}{$\mathbf{0.52}$} \\
Qwen2.5-14B  & \textcolor{darkred}{$\mathbf{-0.52}$} & $0.02$ & \textcolor{darkgreen}{$\mathbf{0.67}$} & $0.37$ & $0.38$ & \textcolor{darkred}{$\mathbf{-0.60}$} & \textcolor{darkgreen}{$\mathbf{0.73}$} & $0.40$ & \textcolor{darkred}{$\mathbf{-0.80}$} & \textcolor{darkred}{$\mathbf{-0.60}$} & \textcolor{darkgreen}{$\mathbf{0.90}$} & \textcolor{darkgreen}{$\mathbf{0.83}$} \\
Qwen3-8B     & $-0.09$ & $0.13$ & \textcolor{darkgreen}{$\mathbf{0.67}$} & \textcolor{darkgreen}{$\mathbf{0.63}$} & \textcolor{darkgreen}{$\mathbf{0.51}$} & $-0.45$ & \textcolor{darkgreen}{$\mathbf{0.86}$} & \textcolor{darkgreen}{$\mathbf{0.63}$} & $-0.01$ & $-0.40$ & \textcolor{darkgreen}{$\mathbf{0.61}$} & \textcolor{darkgreen}{$\mathbf{0.54}$} \\
Qwen3-14B    & $-0.16$ & $0.03$ & \textcolor{darkgreen}{$\mathbf{0.63}$} & $0.45$ & \textcolor{darkgreen}{$\mathbf{0.73}$} & $-0.37$ & \textcolor{darkgreen}{$\mathbf{0.78}$} & \textcolor{darkgreen}{$\mathbf{0.71}$} & $-0.49$ & $-0.45$ & \textcolor{darkgreen}{$\mathbf{0.82}$} & \textcolor{darkgreen}{$\mathbf{0.60}$} \\
HuatuoGPT-o1-8B & $0.20$ & $-0.20$ & \textcolor{darkgreen}{$\mathbf{0.56}$} & $-0.18$ & \textcolor{darkgreen}{$\mathbf{0.50}$} & \textcolor{darkred}{$\mathbf{-0.76}$} & \textcolor{darkgreen}{$\mathbf{0.77}$} & \textcolor{darkgreen}{$\mathbf{0.85}$} & $0.25$ & \textcolor{darkred}{$\mathbf{-0.89}$} & \textcolor{darkgreen}{$\mathbf{0.57}$} & $0.47$ \\
MedGemma1.5-4B  & $0.32$ & $-0.25$ & \textcolor{darkgreen}{$\mathbf{0.62}$} & $0.14$ & \textcolor{darkgreen}{$\mathbf{0.69}$} & \textcolor{darkred}{$\mathbf{-0.71}$} & \textcolor{darkgreen}{$\mathbf{0.75}$} & \textcolor{darkgreen}{$\mathbf{0.54}$} & $0.24$ & \textcolor{darkred}{$\mathbf{-0.53}$} & $0.32$ & $0.49$ \\
\bottomrule
\end{tabular}
\end{center}
\vspace{-3mm}
\end{table}

\textbf{Knowledge possession alone weakly predicts accuracy.}
Although $\rho_{R,A}$ is consistently positive and usually strong, $\rho_{K,A}$ is more variable and frequently near zero or negative; five of six MedQA cells have absolute value below $0.50$, with one at $-0.52$. This indicates that recognizing the reference knowledge under controlled MCQ probes does not reliably translate into answering the original question. The gap is precisely the phenomenon our recall axis is designed to isolate.

\textbf{Knowledge and recall are often negatively correlated.} $\rho_{K,R}$ is frequently negative, particularly on the more knowledge-centric MedMCQA and MMLU-Med. One possible explanation is a \emph{local confidence trap}: in these knowledge-centric benchmarks, models with stronger knowledge recognition may rely on a small set of high-confidence knowledge associations, leading to narrower recalled sets and lower overall coverage. In contrast, the weaker $K$–$R$ tension on MedQA may reflect its more diagnosis-oriented clinical-vignette format, where answering a question requires integrating patient cues and activating broader reasoning chains rather than recognizing individual knowledge items in isolation. Although this interpretation remains speculative, the empirical pattern is clear: strong knowledge recognition does not necessarily translate into strong open-ended recall, suggesting that the two abilities should be evaluated separately.

\textbf{Recall is the measured ability most consistently associated with downstream accuracy.}
The $\rho_{R,A}$ column is positive in every model--dataset cell and usually large: it ranges from $+0.32$ to $+0.90$, with 17 of 18 cells at or above $+0.50$. Thus, among our measured abilities, recall tracks downstream accuracy most reliably: models that surface the relevant knowledge are substantially more likely to answer correctly, regardless of scale or training paradigm. This consistency across six heterogeneous models suggests that recall, as measured by our diagnostic protocol, is a strong and actionable correlate of medical QA accuracy, beyond knowledge recognition alone.

\textbf{Recall and inference are positively correlated.}
$\rho_{R,I}$ is generally positive and often large, indicating that models with weaker recall also tend to perform worse on inference, even when the relevant knowledge is explicitly provided. This suggests that recall and inference are partially coupled: models that fail to surface relevant knowledge may also be less effective at identifying, selecting, and using that knowledge once it is available. This finding highlights a limitation of retrieval-only approaches. Simply supplying missing knowledge may not fully close the performance gap, because low-recall models also tend to be weaker at reasoning over the provided knowledge. Improving the model’s own recall may therefore be necessary, rather than relying on external retrieval alone.

\subsection{Within-Question Recall Intervention}
\label{sec:recall-intervention}

The recall--accuracy correlation in Section~\ref{sec:correlation-findings} could partly reflect question difficulty. We therefore compare answer accuracy on the same question using equal-size knowledge sets selected for low or high recall scores, or selected at random, from the answering model's own generations. All candidate knowledge is generated by the answering model itself, using the same prompt as in our recall evaluation, without external retrieval. Since the knowledge originates from the model itself and the original questions remain unchanged, the intervention varies recalled knowledge without changing the underlying question difficulty, thereby controlling for question-difficulty confounding. A No-Recall condition serves as the baseline.

\begin{table}[H]
\vspace{-3mm}
\caption{Within-question recall intervention (answer accuracy, \%). The answering model receives no recall or an equal-size set of its own knowledge points selected for low or high recall scores or selected at random. Results are Avg@4.}
\label{tab:recall-intervention}
\vspace{2mm}
\centering
\footnotesize
\setlength{\tabcolsep}{5pt}
\begin{tabular}{llrrrr}
\toprule
\textbf{Model} & \textbf{Benchmark} & \textbf{No recall} & \textbf{Low} & \textbf{Random} & \textbf{High} \\
\midrule
Qwen3-8B & MedQA    & 78.3 & 75.1 & 78.9 & \textbf{81.6} \\
         & MedMCQA  & 64.5 & 62.8 & 64.0 & \textbf{65.2} \\
         & MMLU-Med & 82.3 & 81.2 & 82.7 & \textbf{84.5} \\
\midrule
HuatuoGPT-o1-8B & MedQA    & 72.3 & 70.8 & 73.9 & \textbf{74.5} \\
                & MedMCQA  & 60.6 & 57.7 & 58.8 & \textbf{60.8} \\
                & MMLU-Med & 74.8 & 73.9 & 75.7 & \textbf{77.1} \\
\bottomrule
\end{tabular}
\vspace{-3mm}
\end{table}

For each question, we generate four recall outputs, pool and deduplicate their knowledge points, and set $N$ to the average number of knowledge points per output. We then construct three equally sized ($N$-point) sets by selecting the highest-scoring, lowest-scoring, or randomly sampled knowledge points based on their recall score to the reference knowledge. We average answer accuracy over four generations in each condition.

Table~\ref{tab:recall-intervention} shows that High-Recall raises answer accuracy by 2.4--6.5 percentage points over Low-Recall across all six model--benchmark settings and also exceeds Random-Recall in every setting. Low-Recall falls below No-Recall in all six, indicating that additional recalled content can hinder answering when it scores poorly on coverage. These within-question results strengthen the evidence that measured recall is relevant to downstream accuracy, beyond the cross-question association alone.

\subsection{Reinforcement Learning Yields Limited Gains in the Low-Recall Regime}
\label{sec:rl-findings}

\begin{wrapfigure}{r}{0.6\linewidth}
\centering
\vspace{-5mm}
\includegraphics[width=\linewidth]{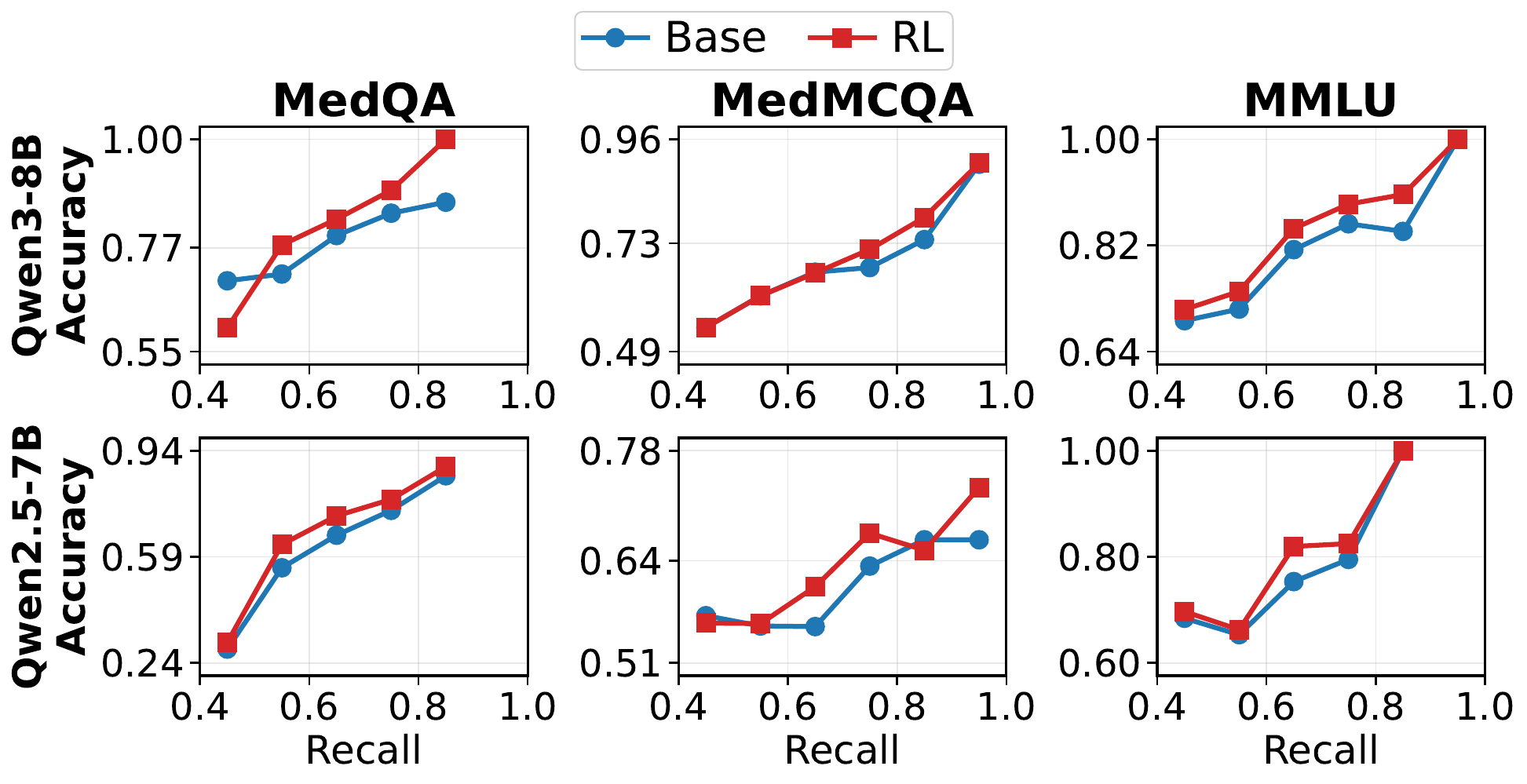}
\vspace{-7mm}
\caption{Effect of GRPO-based reinforcement learning on accuracy across recall score intervals.}
\vspace{-4mm}
\label{fig:recall-rl}
\end{wrapfigure}

The correlations in Section~\ref{sec:correlation-findings} and the within-question intervention in Section~\ref{sec:recall-intervention} suggest that limited recall constrains answer accuracy. We next ask whether standard reinforcement learning alleviates this low-recall bottleneck. To investigate, we train Qwen3-8B and Qwen2.5-7B with GRPO~\citep{shao2024deepseekmath} and examine how RL changes answer accuracy across different levels of initial recall ability. Specifically, we group questions by the \emph{base model}’s recall score and measure post-RL accuracy within each group. We use the pre-RL recall score for stratification because RL can change instruction-following behavior and thus affect responses to the recall-elicitation prompt, making direct pre- and post-RL recall comparisons difficult to interpret. As shown in Figure~\ref{fig:recall-rl}, the gains from RL are concentrated in the \emph{medium-to-high recall regime}. When the base model already recalls a substantial portion of the relevant knowledge, RL can improve how that knowledge is used to derive the final answer. In contrast, for questions in the \emph{low-recall regime}, RL provides little improvement, suggesting that an end-to-end correctness signal alone is insufficient to recover knowledge that the model fails to recall, thereby limiting further gains in answer accuracy.
Together, the correlations, matched intervention, and low-recall GRPO results support treating limited recall as a practical bottleneck in these medical QA settings. They motivate a training approach that makes recall an explicit optimization target within answer generation.

\FloatBarrier

\section{Method}
\label{sec:method}

\begin{figure}[t]
\begin{center}
\includegraphics[width=0.9\linewidth]{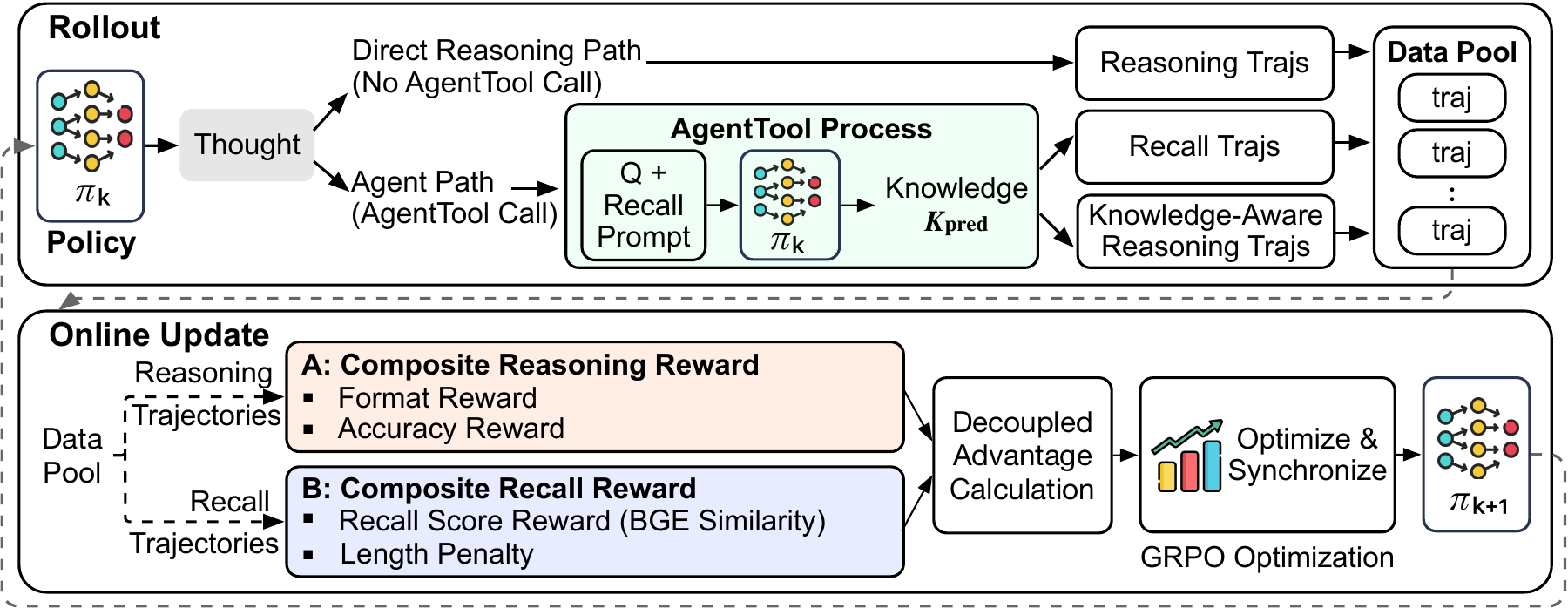}
\end{center}
\vspace{-3mm}
\caption{Overview of AgentTool RL. The policy either answers directly or invokes AgentTool, which performs recall in an isolated context and returns $\mathcal{K}_{\text{pred}}$ for subsequent reasoning. Reasoning and recall trajectories are optimized with separate rewards and decoupled advantages under GRPO.}
\label{fig:method-overview}
\vspace{-2mm}
\end{figure}

Building on the above findings, we propose a two-stage AgentTool training framework. \textbf{Stage 1} uses supervised fine-tuning (SFT) to familiarize the model with two response modes: answering directly without tool use, and invoking a recall tool before producing the final answer. \textbf{Stage 2} applies reinforcement learning to the resulting agentic policy, improving recall generation and final-answer reasoning while leaving the model free to decide on demand whether to invoke the AgentTool. Figure~\ref{fig:method-overview} overviews the Stage 2 pipeline.

\subsection{Stage 1: Behavior Cloning}
\label{sec:sft}

The goal of Stage 1 is to initialize the policy with the basic interaction patterns required for AgentTool use. We construct a cold-start SFT dataset with two types of trajectories. \textbf{Direct reasoning trajectories}: given the original question $q$ and answer options, the model directly produces the reasoning process and final answer without invoking the AgentTool. \textbf{AgentTool trajectories}: the model first invokes the AgentTool, receives a tool response containing recalled knowledge, and then produces the final answer conditioned on the returned knowledge.
AgentTool trajectories also contain supervision for the internal recall process. Under the recall prompt $p_{\text{recall}}$, the model takes the question $q$ as input and generates the recalled knowledge as the tool response. We pair direct and AgentTool trajectories over the same training questions, so behavior cloning teaches response modes rather than changing question coverage. Thus, Stage 1 initializes a unified policy for direct answering, tool execution, and tool-conditioned answering. This stage is intended to initialize the prescribed response and tool-use formats rather than to inject additional medical capability.

\subsection{Stage 2: AgentTool RL}
\label{sec:rl}

After behavior cloning, the policy is exposed to both direct reasoning and AgentTool-based reasoning modes. Stage 2 further optimizes this agentic policy with RL. For each question $q$, a rollout either answers directly or invokes the AgentTool during reasoning. If invoked, the tool runs in an isolated recall context $(p_{\text{recall}}, q)$ to generate $\mathcal{K}_{\text{pred}}$, which is returned to the main context. We organize the resulting data into two trace types: \textbf{reasoning trajectories}, covering the complete answer-generation process in both direct and AgentTool paths, and \textbf{recall trajectories}, covering only the recall process.

\textbf{Reward Design.}
We assign rewards according to trajectory type. Each reasoning trajectory receives
\begin{equation}
r_{\text{main}} = r_{\text{fmt}} + r_{\text{ans}},
\label{eq:main-reward}
\end{equation}
where $r_{\text{fmt}}$ rewards the required output format and $r_{\text{ans}}$ rewards answer correctness. This is applied uniformly to both direct and AgentTool reasoning trajectories, so the policy is free to invoke the tool whenever it improves the final answer. 
In contrast, each recall-process trajectory receives a separate recall reward:
\begin{equation}
r_{\text{recall}} = R(q) - \frac{|\mathcal{K}_{\text{pred}}|}{C},
\label{eq:recall-reward}
\end{equation}
where $R(q)$ is the recall score defined in Eq.~\ref{eq:recall}, $|\mathcal{K}_{\text{pred}}|$ denotes the number of recalled knowledge points, and $C$ is a normalization constant. Together, this length-regularized objective rewards coverage of the reference knowledge while discouraging excessive or loosely related enumeration.

\textbf{Decoupled Advantage Computation.}
For each question $q$, we compute advantages separately for reasoning and recall-process trajectories. All reasoning trajectories form one group and use $r_{\text{main}}$, while AgentTool recall trajectories form another group and use $r_{\text{recall}}$. Within each group, the advantage is computed by normalizing rewards:
\begin{equation}
\hat{A}=
\frac{r-\mu_r}{\sigma_r},
\label{eq:advantage}
\end{equation}
where $\mu_r$ and $\sigma_r$ are the mean and standard deviation of rewards within the corresponding group. The training batch is the union of the two groups.

\textbf{GRPO Optimization.}
We optimize the policy with GRPO~\citep{shao2024deepseekmath} over the union of reasoning and recall trajectories. The group-wise advantages defined above keep their credit assignment separate while updating the same policy.

\textbf{Capability-Specific Credit Assignment and Adaptive Execution.}
AgentTool RL transforms parametric recall from an implicit part of answer generation into an explicitly optimized, on-demand capability. Rather than optimizing recall and reasoning solely through final-answer correctness, our framework separates them into distinct trajectories with capability-specific credit assignment. The isolated recall trajectory is optimized using a dedicated recall reward and independently computed group-wise advantages, providing direct supervision for knowledge recall. Meanwhile, the main reasoning trajectory is optimized using the final-answer reward, which also guides the decision of whether to invoke the recall tool.
This design enables a unified policy to jointly learn \emph{how to recall} relevant knowledge and \emph{when to recall}, while avoiding unnecessary or potentially harmful recall.

\FloatBarrier

\section{Experiments}
\label{sec:experiments}

\subsection{Experimental Setup}
\label{sec:setup}

\textbf{Training Data.} We use 19,178 QA pairs from the MedQA and MedMCQA training splits provided by \citet{liu2025beyond}. Among them, 8,000 questions are annotated with generated reference knowledge points. For Stage~1 (behavior cloning), we sample 4,000 of these questions and generate two paired cold-start trajectories for each question using GPT-5-mini: one direct reasoning trajectory and one AgentTool trajectory. For Stage~2 (AgentTool RL), we rollout on all 19,178 training questions and apply the recall reward only to questions with generated reference knowledge. Appendix~\ref{app:cold-start-data} details data construction, Appendix~\ref{app:prompts} reproduces the prompts, Appendix~\ref{app:implementation} gives training settings, and Table~\ref{tab:teacher-eval} in Appendix~\ref{app:additional-controls} reports the teacher model's benchmark performance.

\textbf{Benchmarks.} We evaluate on five medical QA datasets spanning in-domain and out-of-distribution settings. \textbf{In-domain:} MedQA-USMLE~\citep{jin2021disease} and MedMCQA~\citep{pal2022medmcqa} test sets. \textbf{Out-of-distribution:} MMLU-Med~\citep{hendrycks2021measuring}, PubMedQA~\citep{jin2019pubmedqa}, and MedXpert~\citep{zuo2025medxpert}.

\textbf{Baselines.} We evaluate off-the-shelf general and medical LLMs, including Qwen3-8B, Qwen3.5-9B, HuatuoGPT-o1-8B~\citep{chen2024huatuogpt}, MedGemma1.5-4B, and AlphaMed-8B. We compare standard SFT and GRPO on each Qwen backbone, and construct a Self-Ask-style RL baseline on Qwen3-8B using Self-Ask prompting~\citep{press2023measuring} with GRPO. Self-Ask generates intermediate factual questions in the main context but receives only final-answer reward. We also include an agentic RAG baseline trained with matched SFT and GRPO using the medical retrieval configuration of \citet{wu2026conflict}. We repeat the full AgentTool pipeline on Qwen3.5-9B to assess backbone robustness. Further baseline settings, including retrieval and training details, are provided in Appendix~\ref{app:implementation}.

\subsection{Main Results}
\label{sec:main-results}

Table~\ref{tab:main-results} reports accuracy on five medical QA benchmarks. 
\begin{table}[t]
\vspace{-3mm}
\caption{Main results (accuracy, \%) on five medical QA benchmarks. The Qwen3-8B SFT row uses the 8K paired Stage~1 trajectories; its GRPO row starts from 4K direct-only SFT. \textbf{Bold} / \underline{underline} mark the best / second best per column across reported models.}
\label{tab:main-results}
\begin{center}
\small
\setlength{\tabcolsep}{4pt}
\begin{tabular*}{\linewidth}{@{\extracolsep{\fill}} l cc ccc c @{}}
\toprule
& \multicolumn{2}{c}{\textbf{In-domain}} & \multicolumn{3}{c}{\textbf{Out-of-distribution}} & \\
\cmidrule(lr){2-3}\cmidrule(lr){4-6}
\textbf{Model} & MedQA & MedMCQA & MMLU-Med & PubMedQA & MedXpert & \textbf{Avg.} \\
\midrule
\multicolumn{7}{@{}l}{\textcolor{gray}{\textit{Off-the-shelf models}}} \\
Qwen3-8B          & 78.1 & 64.6 & 82.6 & 77.3 & 17.8 & 64.1 \\
Qwen3.5-9B        & 87.8 & 70.9 & 85.9 & 79.1 & 27.3 & 70.2 \\
HuatuoGPT-o1-8B   & 72.6 & 60.4 & 75.5 & 79.2 & 16.8 & 60.9 \\
MedGemma1.5-4B       & 69.1 & 59.8 & 69.7 & 67.6 & 16.4 & 56.5 \\
AlphaMed-8B       & 76.2 & 64.7 & 75.9 & 80.4 & 22.1 & 63.9 \\
\midrule
\multicolumn{7}{@{}l}{\textcolor{gray}{\textit{Agentic baselines}}} \\
Qwen3-8B + Self-Ask & 82.8 & 66.2 & 83.4 & 79.6 & 20.6 & 66.5 \\
Agentic RAG         & 84.7 & 68.3 & \underline{86.1} & 77.9 & 22.1 & 67.8 \\
\midrule
\multicolumn{7}{@{}l}{\textcolor{gray}{\textit{Qwen3-8B training variants}}} \\
Qwen3-8B + SFT    & 78.4 & 64.7 & 82.3 & 77.6 & 17.8 & 64.2 \\
Qwen3-8B + GRPO   & 82.5 & 65.7 & 83.5 & 79.1 & 20.4 & 66.2 \\
\textbf{AgentTool RL} (Qwen3-8B) & 86.3 & 69.2 & 85.3 & \textbf{80.9} & 24.2 & 69.2 \\
\midrule
\multicolumn{7}{@{}l}{\textcolor{gray}{\textit{Qwen3.5-9B training variants}}} \\
Qwen3.5-9B + SFT  & 87.9 & 71.4 & 85.4 & 79.0 & 26.7 & 70.1 \\
Qwen3.5-9B + GRPO & \underline{90.5} & \underline{72.9} & 85.9 & 79.5 & \underline{28.0} & \underline{71.4} \\
\textbf{AgentTool RL} (Qwen3.5-9B) & \textbf{92.5} & \textbf{76.1} & \textbf{87.0} & \underline{80.6} & \textbf{32.8} & \textbf{73.8} \\
\bottomrule
\end{tabular*}
\end{center}
\vspace{-5mm}
\end{table}

Among Qwen3-8B methods without external retrieval, \textbf{AgentTool RL achieves the best result on every benchmark}, improving average accuracy from 64.1\% to 69.2\%. 
It outperforms standard GRPO by $+3.0$ points and Self-Ask by $+2.7$ points. 
These comparisons distinguish two alternatives: GRPO applies end-to-end RL without decomposition, while Self-Ask introduces additional intermediate reasoning within the same context to elicit potentially missing parametric knowledge. AgentTool RL improves over both, suggesting that its gains do not come merely from RL training or generating additional recall-oriented reasoning. Instead, the results support the benefit of explicitly separating recall from final-answer reasoning and optimizing the recall process with a dedicated reward.
Compared to GRPO, AgentTool RL brings greater gains in MedQA ($+3.8$), MedMCQA ($+3.5$) and MedXpert ($+3.8$), where answering often depends on retrieving clinical knowledge before reasoning. 
The gains are smaller on PubMedQA ($+1.8$), where the input already provides the relevant biomedical abstract, and on MMLU-Med ($+1.8$), where the Qwen3-8B base model already reaches 82.6\%, leaving less room for improvement from addressing recall failures. 
The same trend holds on the stronger Qwen3.5-9B backbone: AgentTool RL again ranks first among Qwen3.5-9B variants on every benchmark, with the largest gains on MedXpert ($+4.8$) and MedMCQA ($+3.2$). The untuned Qwen3.5-9B averages $70.2$\%, close to its SFT checkpoint ($70.1$\%), so the subsequent gain is not explained by SFT alone. Together, these results show consistent benefits across backbones, especially when parametric recall remains an important bottleneck.

\FloatBarrier
\textbf{External-retrieval comparison.}
The agentic RAG baseline in Table~\ref{tab:main-results} reaches $67.8$\% average accuracy, versus $69.2$\% for AgentTool RL. RAG does better on MMLU-Med ($86.1$\% versus $85.3$\%), while AgentTool RL leads on the other four benchmarks. External retrieval remains useful when needed evidence is absent from, outdated in, or difficult to verify from model parameters. These main results focus on accuracy; Appendix~\ref{app:additional-controls} (Table~\ref{tab:efficiency}) provides detailed comparisons of generated-token counts and inference latency.

\subsection{Analysis}
\label{sec:exp-analysis}

\begin{wrapfigure}{r}{0.6\linewidth}
\centering
\vspace{-5mm}
\includegraphics[width=\linewidth]{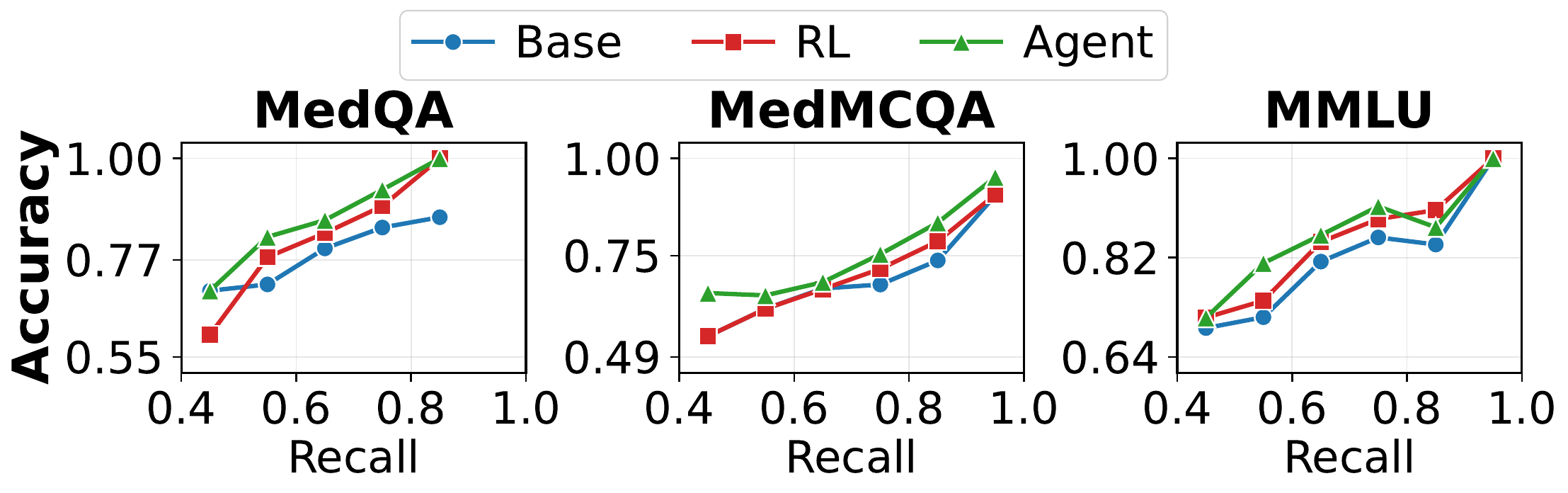}
\vspace{-7mm}
\caption{Accuracy across base-model recall score intervals for the base model, standard GRPO, and AgentTool RL.}
\vspace{-4mm}
\label{fig:recall-agent}
\end{wrapfigure}

\textbf{AgentTool RL improves the low-recall regime.}
Section~\ref{sec:rl-findings} showed that standard GRPO mainly improves medium- and high-recall questions, while leaving low-recall cases largely unchanged. We repeat the same stratified analysis for AgentTool RL by binning test questions according to the \emph{base model}'s recall score and comparing its accuracy with GRPO. As shown in Figure~\ref{fig:recall-agent}, AgentTool RL generally improves accuracy across recall intervals, with the largest gains concentrated in the low- and middle-recall bins where GRPO shows limited progress.
This pattern suggests that AgentTool provides more direct supervision for recall failures. When relevant knowledge is not recalled, end-to-end answer supervision offers only an indirect signal, whereas AgentTool isolates recall and optimizes its coverage with a dedicated reward, improving performance where standard GRPO is least effective.

\textbf{Recall quality improves directly.}
To assess whether AgentTool RL improves recall without encouraging factual errors, we compare recall before and after training. We use the same held-out questions and recall prompt in both conditions, ask Claude-5-Sonnet to judge whether each generated knowledge point contains a factual error, and compute the error rate as the fraction of points flagged. Table~\ref{tab:factuality-audit} shows mean recall gains of $0.072$ on MedQA, $0.061$ on MedMCQA, and $0.059$ on MMLU-Med; factual error rates decrease on MedQA and MMLU-Med and rise by $0.2\%$ on MedMCQA. These results indicate improved measured recall without systematic factuality deterioration in the tested settings.

\begin{table}[!t]
\vspace{-3mm}
\caption{Recall coverage and factual error rates before and after AgentTool RL on the same held-out questions. Claude-5-Sonnet judges factual errors.}
\label{tab:factuality-audit}
\centering
\small
\begin{tabular}{lrrr}
\toprule
\textbf{Metric} & \textbf{MedQA} & \textbf{MedMCQA} & \textbf{MMLU-Med} \\
\midrule
$\Delta$ Recall & $+0.072$ & $+0.061$ & $+0.059$ \\
Factual error rate before RL (\%) & 13.1 & 18.2 & 14.7 \\
Factual error rate after RL (\%) & 12.3 & 18.4 & 7.2 \\
\bottomrule
\end{tabular}
\vspace{-3mm}
\end{table}

\begin{table}[!t]
\vspace{-3mm}
\caption{Qwen3-8B mechanism controls and ablations (accuracy, \%). Matched-SFT GRPO controls for paired Stage~1 supervision; Same-Context Recall keeps separate recall and answer rewards without an isolated recall context.}
\label{tab:ablation}
\begin{center}
\small
\setlength{\tabcolsep}{4pt}
\begin{tabular*}{\linewidth}{@{\extracolsep{\fill}} l cc ccc c @{}}
\toprule
& \multicolumn{2}{c}{\textbf{In-domain}} & \multicolumn{3}{c}{\textbf{Out-of-distribution}} & \\
\cmidrule(lr){2-3}\cmidrule(lr){4-6}
\textbf{Method} & MedQA & MedMCQA & MMLU-Med & PubMedQA & MedXpert & \textbf{Avg.} \\
\midrule
GRPO (4K direct SFT)                 & 82.5 & 65.7 & 83.5 & 79.1 & 20.4 & 66.2 \\
GRPO (8K paired SFT)                 & 83.1 & 66.4 & 82.5 & 78.7 & 20.9 & 66.3 \\
Same-Context Recall                  & 83.4 & 65.8 & 82.7 & 79.8 & 20.9 & 66.5 \\
\midrule
AgentTool without $r_{\text{recall}}$ & 84.9 & 67.5 & 84.9 & 79.3 & 22.9 & 67.9 \\
AgentTool RL (full)                  & \textbf{86.3} & \textbf{69.2} & \textbf{85.3} & \textbf{80.9} & \textbf{24.2} & \textbf{69.2} \\
Forced Recall                        & 83.3 & 66.1 & 82.1 & 79.3 & 21.3 & 66.4 \\
\bottomrule
\end{tabular*}
\end{center}
\vspace{-3mm}
\end{table}

\subsection{Ablation Study}
\label{sec:ablation}

\textbf{Matched-SFT control.}
Table~\ref{tab:ablation} places the new controls beside the component ablations. Starting standard GRPO from the \emph{same} 8K paired Stage~1 checkpoint as AgentTool RL yields $66.3$\% average accuracy, almost unchanged from $66.2$\% with 4K direct-only SFT; additional teacher-generated trajectories therefore do not explain the full gain.

\textbf{Same-context recall control.}
Using the same paired Stage~1 SFT questions and supervision, we convert each AgentTool trajectory into one response: its recall output appears in a \texttt{<knowledge\_points>} block before the subsequent reasoning and answer. During RL, tokens through that block receive the recall reward, while later reasoning and answer tokens receive the final-answer reward. The model thus recalls and answers under one prompt, without an isolated tool call or an on-demand invocation decision.

Although both methods optimize recall separately, sharing the answer context may steer recalled points toward the anticipated answer. AgentTool uses a dedicated recall prompt and scores $0.034$--$0.036$ higher on the three diagnostic benchmarks (Table~\ref{tab:same-context-recall}, Appendix~\ref{app:additional-controls}). Same-Context Recall ($66.5$\%) and Forced Recall ($66.4$\%), which always invokes the isolated tool, have nearly identical final-answer accuracy; adaptive AgentTool RL reaches $69.2$\% (Table~\ref{tab:ablation}). These comparisons suggest that selecting when to recall is important for translating recall quality into answer gains.

\textbf{Each component contributes.}
Adding the adaptive AgentTool workflow to standard RL improves all five benchmarks, increasing average accuracy from $66.2$\% to $67.9$\% in Table~\ref{tab:ablation}. Adding $r_{\text{recall}}$ yields a further $1.3$-point average gain, reaching $86.3$ on MedQA, $69.2$ on MedMCQA, $85.3$ on MMLU-Med, $80.9$ on PubMedQA, and $24.2$ on MedXpert. Together with the matched-SFT and same-context controls, this supports a contribution from recall-specific optimization and adaptive isolated execution.

\textbf{On-demand invocation is necessary.}
The \emph{Forced Recall} variant is an always-call AgentTool baseline: during both training and evaluation, every rollout is required to invoke the recall tool. It uses the same recall tool and recall reward, but removes the policy's ability to decide when the tool should be invoked. It performs substantially worse than the full method on all benchmarks and also underperforms the GRPO baseline on MMLU-Med, showing that recall is not universally helpful. When the model can directly answer the question, an unconditional recall step may introduce noisy or redundant context and interfere with direct reasoning. The learned policy instead invokes the tool selectively; Appendix~\ref{app:tool-use-dynamics} reports benchmark-specific invocation rates (Table~\ref{tab:test-time-tool-invocation}) and their training trajectory (Figure~\ref{fig:tool-use-ratio}). This result also argues against a pure ``more test-time tokens'' explanation: Forced Recall generates an additional recall trajectory for every question, yet it is consistently worse than the learned on-demand policy. Therefore, the gains of AgentTool come not from always recalling more knowledge or using more reasoning tokens, but from learning when recall should be invoked.

\FloatBarrier

\section{Related Work}
\label{sec:related-work}

\textbf{Medical QA and diagnostic evaluation of LLMs.}
LLMs have been adapted to medical question answering either by prompting general-purpose models~\citep{singhal2023large,nori2023capabilities,singhal2025toward} or by domain-specific training~\citep{chen2024huatuogpt,wu2024pmc,wu2025medreason}. Progress, however, is still measured primarily by accuracy on exam-style benchmarks~\citep{jin2021disease,pal2022medmcqa,hendrycks2021measuring,jin2019pubmedqa,zuo2025medxpert}, which conflates heterogeneous failure modes. Complementary diagnostic studies probe individual capabilities, including factual recall~\citep{kandpal2023large,petroni2019language}, chain-of-thought faithfulness~\citep{turpin2023language}, calibration~\citep{kadavath2022language}, test-time scaling~\citep{huang2025m1}, and shortcut learning~\citep{zi2026shattering}. Closest to our work, \citet{thapa2025disentangling} disentangle knowledge from reasoning and show that the two can fail independently. We extend this perspective with a three-way decomposition into \emph{knowledge}, \emph{recall}, and \emph{inference}, isolating recall as a distinct axis and linking this diagnosis to a targeted training intervention.
The decomposition is also motivated by illness script theory in medical education, which describes how stored knowledge is activated by case cues and used in diagnostic interpretation~\citep{charlin2000scripts,charlin2007scripts,schmidt2007expertise}. Our probes operationalize a related distinction for static multiple-choice QA; they do not measure all dimensions of clinical expertise.

\textbf{RL and agentic reasoning in medicine.}
Reinforcement learning with verifiable rewards has become a common recipe for improving medical LLM reasoning, as seen in HuatuoGPT-o1~\citep{chen2024huatuogpt}, Fleming-R1~\citep{liu2025fleming}, AlphaMed~\citep{liu2025beyond}, and Med-U1~\citep{zhang2025medu1}. However, these methods largely follow an end-to-end training paradigm: the model generates a complete reasoning trajectory and is optimized mainly by final-answer correctness. As shown in Section~\ref{sec:rl-findings}, such a signal provides weak credit assignment for low-recall questions, where the model fails before reasoning begins by not surfacing the relevant knowledge.
A related agentic line augments medical reasoning with retrieval or search~\citep{lu2025medr3,xu2025rar2,wang2025medrwr,shi2025searchrag,li2025ur2,wu2026conflict}, where deciding when and how to query external sources becomes a key component~\citep{jeong2024adaptiverag}. Search and RAG expand the evidence available through external corpora; our method trains the model to surface knowledge from its own parameters. Query formulation may itself require activating relevant concepts, but external retrieval remains valuable when knowledge is absent, outdated, or needs verification. The two approaches are therefore complementary; Table~\ref{tab:main-results} reports a direct RAG comparison, Appendix~\ref{app:implementation} details its setup, and Appendix~\ref{app:additional-controls} reports inference cost.

\FloatBarrier

\section{Conclusion}
\label{sec:conclusion}

We introduced a diagnostic framework that decomposes static medical QA into Knowledge, Recall, and Inference. Across three benchmarks, Recall is most consistently associated with accuracy, and a within-question recall intervention supports the downstream relevance of the measured coverage. AgentTool RL isolates parametric recall as an explicit tool and optimizes recall and reasoning with decoupled rewards. Across five benchmarks it outperforms GRPO on both tested backbones, improves measured recall after training, and exceeds an agentic RAG comparator on four of five datasets.
Although some exam benchmarks are becoming saturated for frontier models, the 8B--9B backbones studied here retain substantial headroom, especially on MedMCQA and MedXpert. Future work can evaluate the framework on interactive clinical benchmarks and develop more accurate recall scores that consider factual correctness alongside knowledge coverage. Whether factuality-aware recall scoring can provide an effective and computationally practical RL signal requires further study.

\FloatBarrier

\subsection*{AI Use Statement} 

In this work, generative AI tools were used to construct and judge specified experimental artifacts. GPT-5-mini generated reference knowledge points, knowledge-probe questions, and cold-start SFT trajectories; it also supplied auxiliary recall-coverage judgments and the complexity labels used in Appendix~\ref{app:complexity}. Claude-4.5-Sonnet assessed the medical correctness and relevance of generated reference knowledge, and Claude-5-Sonnet judged factual errors in generated recall for Table~\ref{tab:factuality-audit}. Generative AI tools also assisted literature discovery and manuscript readability. Apart from these disclosed generation, labeling, and judging roles, they were not used for research ideation, hypothesis formulation, experimental design, result interpretation, method implementation, or the development or proof of mathematical claims. The knowledge-quality evaluation was calibrated against a medically trained annotator on 150 stratified questions. All AI-generated experimental artifacts and AI-assisted text were reviewed by the authors, who take full responsibility for the content of this work.

\bibliography{iclr2027_conference}
\bibliographystyle{iclr2027_conference}

\appendix
\section{Counterfactual Evidence for the Recall Bottleneck}
\label{app:counterfactual}

The strong $R$--$A$ correlation reported in Section~\ref{sec:correlation-findings} can reflect either an addressable recall bottleneck or a correlation induced by question difficulty. A common reviewer concern is that hard questions may simultaneously yield low recall and low accuracy, even if recall itself is not on the causal pathway. We therefore use the inference score $I(q)$ as a behavioral counterfactual: because $I(q)$ measures accuracy \emph{when gold knowledge is provided}, it estimates how much performance could improve if the missing knowledge were made available.

\textbf{Knowledge-provision gain.} We define
\begin{equation}
    \Delta(q) = I(q) - A(q),
    \label{eq:delta}
\end{equation}
the gain from adding gold knowledge to the context. If a question is hard mainly because of reasoning complexity, providing gold knowledge should not systematically help low-$R$ questions more than high-$R$ questions. If missing recall is a binding constraint, however, $\Delta$ should be largest in the low-recall regime, producing a negative $\rho_{R,\Delta}$. This is a behavioral counterfactual, not a randomized intervention: $\Delta$ can still be affected by how salient or complete the gold knowledge is on different items. We therefore treat the result as suggestive rather than causally identifying.

\textbf{Shared dependence on $\mathcal{K}_{\text{gold}}$.} A second caveat is that $R(q)$, $I(q)$, and our SFT targets are all defined against the same gold knowledge set. This creates a mechanical link: when $R$ is low, the gold knowledge supplied for $I$ contains more items the model failed to retrieve, so $\Delta$ has more room to increase. We therefore do not claim that this analysis identifies a recall$\to$accuracy causal effect. The pattern is still informative for two reasons. First, $\Delta$ would not be consistently positive, nor reach the observed magnitudes (up to $\sim\!0.4$ in individual model--dataset cells), if the supplied gold points were not answer-bearing. Second, the pattern appears across model families and benchmarks, rather than only for one model's idiosyncratic failures. We therefore read the result as evidence that gold-knowledge injection helps most where native recall was most incomplete, which is the pattern predicted by the recall-bottleneck hypothesis.

\textbf{Empirical pattern.} Table~\ref{tab:delta-correlation} reports $\rho_{R,\Delta}$ across all six models and three benchmarks, computed over the same 40 equal-frequency bins by $R$ used in Section~\ref{sec:analysis}. Recomputing the analysis with the alternative bin counts in Appendix~\ref{app:bins}, $\{20,60,80,100\}$, preserves the sign and qualitative magnitude of every cell. The dominant pattern is negative: \textbf{15 of 18 model--dataset cells} have $\rho_{R,\Delta}<0$. The signal is especially consistent on the Qwen family, where all 12 cells are negative across two model generations (Qwen2.5, Qwen3) and two scales (7B/8B, 14B), with a median $\rho_{R,\Delta}=-0.40$ and a minimum of $-0.92$ on Qwen2.5-7B/MedQA. Subject to the shared-gold-set caveat above, this provides \emph{counterfactual support}---not formal identification---that recall is an addressable factor rather than only a correlate of difficulty.

\begin{table}[H]
\caption{Spearman correlation $\rho_{R,\Delta}$ between recall score $R$ and knowledge-provision gain $\Delta = I - A$, computed over 40 equal-frequency bins by $R$. Negative values indicate that injecting gold knowledge yields larger gains precisely where recall was weakest. Bold marks $|\rho| \geq 0.30$; $\dagger$ marks model--dataset combinations where a secondary inference deficit dampens the gain (see Appendix~\ref{app:counterfactual}).}
\label{tab:delta-correlation}
\begin{center}
\begin{tabular}{l ccc}
\toprule
\textbf{Model} & \textbf{MedQA} & \textbf{MedMCQA} & \textbf{MMLU-Med} \\
\midrule
Qwen2.5-7B     & $\mathbf{-0.92}$ & $-0.21$         & $\mathbf{-0.35}$ \\
Qwen2.5-14B    & $-0.26$         & $\mathbf{-0.46}$ & $\mathbf{-0.33}$ \\
Qwen3-8B       & $\mathbf{-0.38}$ & $\mathbf{-0.51}$ & $\mathbf{-0.38}$ \\
Qwen3-14B      & $\mathbf{-0.43}$ & $\mathbf{-0.51}$ & $\mathbf{-0.46}$ \\
HuatuoGPT-o1-8B   & $\mathbf{-0.68}$ & $+0.07^{\dagger}$ & $-0.06$ \\
MedGemma1.5-4B    & $\mathbf{-0.58}$ & $+0.21^{\dagger}$ & $+0.25^{\dagger}$ \\
\bottomrule
\end{tabular}
\end{center}
\end{table}

\textbf{Interpreting the three exceptions.} The three cells where $\rho_{R,\Delta}\geq0$ (HuatuoGPT-o1-8B on MedMCQA and MedGemma1.5-4B on MedMCQA/MMLU-Med) are not inconsistent with this reading, although the explanation is post hoc. They occur for smaller medical-specialized models on short factoid datasets, where Section~\ref{sec:correlation-findings} already suggests a secondary inference deficit: these models do not fully exploit provided knowledge, so $\Delta$ can remain small even when $R$ is low. The same models show strongly negative $\rho_{R,\Delta}$ on MedQA, where clinical-vignette reasoning makes missing knowledge more costly.

Overall, the counterfactual analysis suggests that recall is most addressable when inference itself is not the limiting factor. When inference is also weak, improving recall alone is insufficient. This distinction motivates our method (Section~\ref{sec:method}): Stage~1 teaches both recall-tool use and tool-conditioned answering (Section~\ref{sec:sft}), while Stage~2 optimizes recall generation and final-answer reasoning with separate rewards.

\FloatBarrier
\section{Full Correlation Results}
\label{app:inference-correlation}

Table~\ref{tab:inference-correlation} reports the complete Spearman correlations among $K$, $R$, $I$, and $A$. It extends the main-text table (Table~\ref{tab:correlation}) with $\rho_{K,I}$ and $\rho_{I,A}$. All coefficients use the same 40 equal-frequency bins as the main diagnostic analysis.

\begin{table}[t]
\caption{Complete Spearman correlation coefficients among Knowledge ($K$), Recall ($R$), Inference ($I$), and downstream Accuracy ($A$), computed over 40 equal-frequency bins on each benchmark. Inference accuracy is measured by augmenting questions with shuffled gold knowledge points. Bold marks $|\rho|\geq 0.50$; \textcolor{darkgreen}{green}/\textcolor{darkred}{red} additionally encode the sign for color readers.}
\label{tab:inference-correlation}
\begin{center}
\small
\begin{tabular}{l cccccc}
\toprule
\textbf{Model} & $\rho_{K,A}$ & $\rho_{K,R}$ & $\rho_{R,A}$ & $\rho_{R,I}$ & $\rho_{K,I}$ & $\rho_{I,A}$ \\
\midrule
\multicolumn{7}{l}{\textit{MedQA}} \\
Qwen2.5-7B   & $0.03$ & $0.34$ & \textcolor{darkgreen}{$\mathbf{0.89}$} & $0.08$ & $0.11$ & $0.27$ \\
Qwen2.5-14B  & \textcolor{darkred}{$\mathbf{-0.52}$} & $0.02$ & \textcolor{darkgreen}{$\mathbf{0.67}$} & $0.37$ & $-0.21$ & \textcolor{darkgreen}{$\mathbf{0.58}$} \\
Qwen3-8B     & $-0.09$ & $0.13$ & \textcolor{darkgreen}{$\mathbf{0.67}$} & \textcolor{darkgreen}{$\mathbf{0.63}$} & $-0.28$ & \textcolor{darkgreen}{$\mathbf{0.57}$} \\
Qwen3-14B    & $-0.16$ & $0.03$ & \textcolor{darkgreen}{$\mathbf{0.63}$} & $0.45$ & $-0.21$ & \textcolor{darkgreen}{$\mathbf{0.63}$} \\
HuatuoGPT-o1-8B & $0.20$ & $-0.20$ & \textcolor{darkgreen}{$\mathbf{0.56}$} & $-0.18$ & $-0.11$ & $0.20$ \\
MedGemma1.5-4B  & $0.32$ & $-0.25$ & \textcolor{darkgreen}{$\mathbf{0.62}$} & $0.14$ & $0.02$ & $0.23$ \\
\midrule
\multicolumn{7}{l}{\textit{MedMCQA}} \\
Qwen2.5-7B   & $0.44$ & $-0.46$ & \textcolor{darkgreen}{$\mathbf{0.64}$} & $0.36$ & $0.10$ & \textcolor{darkgreen}{$\mathbf{0.54}$} \\
Qwen2.5-14B  & $0.38$ & \textcolor{darkred}{$\mathbf{-0.60}$} & \textcolor{darkgreen}{$\mathbf{0.73}$} & $0.40$ & $0.16$ & \textcolor{darkgreen}{$\mathbf{0.61}$} \\
Qwen3-8B     & \textcolor{darkgreen}{$\mathbf{0.51}$} & $-0.45$ & \textcolor{darkgreen}{$\mathbf{0.86}$} & \textcolor{darkgreen}{$\mathbf{0.63}$} & $0.19$ & \textcolor{darkgreen}{$\mathbf{0.80}$} \\
Qwen3-14B    & \textcolor{darkgreen}{$\mathbf{0.73}$} & $-0.37$ & \textcolor{darkgreen}{$\mathbf{0.78}$} & \textcolor{darkgreen}{$\mathbf{0.71}$} & $0.18$ & \textcolor{darkgreen}{$\mathbf{0.83}$} \\
HuatuoGPT-o1-8B & \textcolor{darkgreen}{$\mathbf{0.50}$} & \textcolor{darkred}{$\mathbf{-0.76}$} & \textcolor{darkgreen}{$\mathbf{0.77}$} & \textcolor{darkgreen}{$\mathbf{0.85}$} & $0.25$ & \textcolor{darkgreen}{$\mathbf{0.68}$} \\
MedGemma1.5-4B  & \textcolor{darkgreen}{$\mathbf{0.69}$} & \textcolor{darkred}{$\mathbf{-0.71}$} & \textcolor{darkgreen}{$\mathbf{0.75}$} & \textcolor{darkgreen}{$\mathbf{0.54}$} & $0.21$ & \textcolor{darkgreen}{$\mathbf{0.56}$} \\
\midrule
\multicolumn{7}{l}{\textit{MMLU-Med}} \\
Qwen2.5-7B   & $0.07$ & $-0.29$ & \textcolor{darkgreen}{$\mathbf{0.79}$} & \textcolor{darkgreen}{$\mathbf{0.52}$} & $0.17$ & \textcolor{darkgreen}{$\mathbf{0.54}$} \\
Qwen2.5-14B  & \textcolor{darkred}{$\mathbf{-0.80}$} & \textcolor{darkred}{$\mathbf{-0.60}$} & \textcolor{darkgreen}{$\mathbf{0.90}$} & \textcolor{darkgreen}{$\mathbf{0.83}$} & \textcolor{darkred}{$\mathbf{-0.66}$} & \textcolor{darkgreen}{$\mathbf{0.71}$} \\
Qwen3-8B     & $-0.01$ & $-0.40$ & \textcolor{darkgreen}{$\mathbf{0.61}$} & \textcolor{darkgreen}{$\mathbf{0.54}$} & $-0.24$ & \textcolor{darkgreen}{$\mathbf{0.79}$} \\
Qwen3-14B    & $-0.49$ & $-0.45$ & \textcolor{darkgreen}{$\mathbf{0.82}$} & \textcolor{darkgreen}{$\mathbf{0.60}$} & $-0.19$ & \textcolor{darkgreen}{$\mathbf{0.80}$} \\
HuatuoGPT-o1-8B & $0.25$ & \textcolor{darkred}{$\mathbf{-0.89}$} & \textcolor{darkgreen}{$\mathbf{0.57}$} & $0.47$ & $-0.23$ & \textcolor{darkgreen}{$\mathbf{0.58}$} \\
MedGemma1.5-4B  & $0.24$ & \textcolor{darkred}{$\mathbf{-0.53}$} & $0.32$ & $0.49$ & $-0.02$ & $0.33$ \\
\bottomrule
\end{tabular}
\end{center}
\end{table}

\textbf{Providing knowledge weakens, but does not erase, dependence on native recall.} Comparing the two recall columns, $\rho_{R,I}$ is smaller than $\rho_{R,A}$ in 16 of the 18 model--dataset cells, with the largest gaps on MedQA (e.g., Qwen2.5-7B $0.89\!\rightarrow\!0.08$, HuatuoGPT-o1-8B $0.56\!\rightarrow\!-0.18$, MedGemma1.5-4B $0.62\!\rightarrow\!0.14$). Because $I$ is measured after inserting gold knowledge into the context, this drop means that many low-recall questions become easier once the missing facts are supplied. This is the lever AgentTool RL targets: it turns recall into an explicit, separately rewarded step for the cases where the base model fails to surface the needed knowledge (Section~\ref{sec:rl-findings}). The decoupling is only partial, however. $\rho_{R,I}$ remains positive in most cells and even exceeds $\rho_{R,A}$ for HuatuoGPT-o1-8B on MedMCQA ($0.77\!\rightarrow\!0.85$), indicating that low recall often co-occurs with weaker use of provided knowledge. Thus knowledge provision relieves recall failure but does not make recall irrelevant; improving parametric recall remains complementary to retrieval-based approaches.

\textbf{Inference ability predicts accuracy, especially on simpler reasoning formats.} $\rho_{I,A}$ is positive in every cell and is strongest on MedMCQA ($+0.54$ to $+0.83$) and MMLU-Med ($+0.33$ to $+0.80$). Once a model can answer correctly with the relevant knowledge in context, that ability transfers most directly to benchmarks whose questions often hinge on a compact knowledge association. On MedQA, $\rho_{I,A}$ is weaker and more variable ($+0.20$ to $+0.63$), consistent with its clinical vignettes requiring integration of multiple cues beyond the supplied knowledge points.

\textbf{Knowledge is most positively associated with inference on knowledge-dense questions.} MedMCQA is the only dataset where $\rho_{K,I}$ is consistently positive ($+0.10$ to $+0.25$), matching its consistently positive $\rho_{K,A}$. This is expected for a knowledge-dense, near-factual-lookup format, where recognizing relevant facts is closer to solving the question. On MedQA and MMLU-Med, $\rho_{K,I}$ is near zero or negative (down to $-0.66$ for Qwen2.5-14B on MMLU-Med), echoing the weak $\rho_{K,A}$ there. Recognizing isolated facts is therefore not enough to use them within a reasoning chain, even when they are placed in context. This dissociation motivates treating recall as a separate axis.

\begin{figure}[t]
\begin{center}
\includegraphics[width=\linewidth]{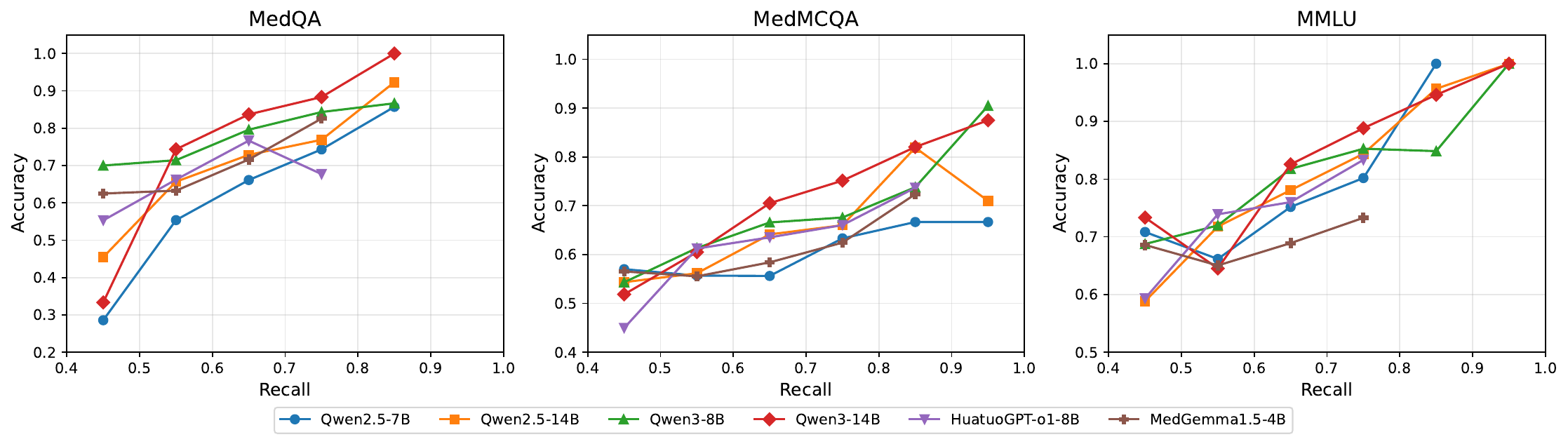}
\end{center}
\caption{Recall score versus downstream accuracy across six models on three medical QA benchmarks. Samples are grouped into bins of width 0.1 by recall score and the mean accuracy within each bin is plotted; bins with fewer than 30 samples are omitted to limit small-bin noise. A consistent positive association between recall and accuracy is observed for every model--benchmark combination.}
\label{fig:recall-vs-acc}
\end{figure}

Figure~\ref{fig:recall-vs-acc} visualizes the recall--accuracy relationship behind the positive $\rho_{R,A}$ column. After grouping samples into 0.1-width recall bins, mean accuracy generally increases with recall across model--benchmark combinations. This provides a direct view of the aggregate trend: models are more likely to answer correctly when they surface the relevant knowledge from their parameters.

\FloatBarrier
\section{Descriptive Statistics of Diagnostic Scores}
\label{app:kri-descriptive}

Table~\ref{tab:kri-mean-var} reports the item-level mean and variance of $K(q)$, $R(q)$, and $I(q)$ before any binning. These statistics provide context for interpreting the correlation results in Section~\ref{sec:correlation-findings}. The Knowledge score is high across all models and datasets, reflecting that the recognition-style probe is often solvable by current medical and general-domain LLMs. However, $K(q)$ is not identical across models or benchmarks, and its weak or negative association with downstream accuracy therefore should not be read as evidence that medical knowledge is irrelevant. Rather, it shows that recognizing the reference facts under controlled probes is not sufficient to ensure that the same facts are retrieved and used in the original question context. Recall scores occupy a lower range than Knowledge scores, consistent with recall being the bottleneck isolated by our framework, while Inference scores retain substantial variance because $I(q)$ is a binary outcome measured after providing the gold knowledge context.

\begin{table}[H]
\caption{Item-level descriptive statistics of Knowledge ($K$), Recall ($R$), and Inference ($I$) before binning. Means and variances are computed over individual questions within each model--dataset pair.}
\label{tab:kri-mean-var}
\centering
\footnotesize
\setlength{\tabcolsep}{3pt}

\begin{tabular*}{\textwidth}{@{\extracolsep{\fill}}llrrrrrr@{}}
\toprule
\textbf{Model} & \textbf{Dataset} &
\multicolumn{2}{c}{$K(q)$} &
\multicolumn{2}{c}{$R(q)$} &
\multicolumn{2}{c}{$I(q)$} \\
\cmidrule(lr){3-4} \cmidrule(lr){5-6} \cmidrule(lr){7-8}
& & Mean & Var. & Mean & Var. & Mean & Var. \\
\midrule
Qwen2.5-7B       & MedQA     & 0.891 & 0.002 & 0.628 & 0.004 & 0.775 & 0.174 \\
Qwen2.5-14B      & MedQA     & 0.923 & 0.001 & 0.652 & 0.004 & 0.838 & 0.136 \\
Qwen3-14B        & MedQA     & 0.940 & 0.001 & 0.665 & 0.004 & 0.903 & 0.088 \\
Qwen3-8B         & MedQA     & 0.918 & 0.001 & 0.653 & 0.004 & 0.863 & 0.118 \\
HuatuoGPT-o1-8B  & MedQA     & 0.887 & 0.002 & 0.595 & 0.003 & 0.834 & 0.139 \\
MedGemma1.5-4B   & MedQA     & 0.865 & 0.003 & 0.628 & 0.003 & 0.782 & 0.170 \\
\midrule
Qwen2.5-7B       & MedMCQA   & 0.879 & 0.003 & 0.642 & 0.006 & 0.661 & 0.224 \\
Qwen2.5-14B      & MedMCQA   & 0.915 & 0.002 & 0.657 & 0.006 & 0.721 & 0.201 \\
Qwen3-14B        & MedMCQA   & 0.930 & 0.002 & 0.672 & 0.005 & 0.771 & 0.177 \\
Qwen3-8B         & MedMCQA   & 0.908 & 0.003 & 0.658 & 0.006 & 0.736 & 0.194 \\
HuatuoGPT-o1-8B  & MedMCQA   & 0.877 & 0.003 & 0.614 & 0.004 & 0.684 & 0.216 \\
MedGemma1.5-4B   & MedMCQA   & 0.834 & 0.005 & 0.634 & 0.004 & 0.610 & 0.238 \\
\midrule
Qwen2.5-7B       & MMLU-Med  & 0.907 & 0.003 & 0.648 & 0.006 & 0.757 & 0.184 \\
Qwen2.5-14B      & MMLU-Med  & 0.941 & 0.002 & 0.669 & 0.006 & 0.831 & 0.140 \\
Qwen3-14B        & MMLU-Med  & 0.956 & 0.001 & 0.680 & 0.005 & 0.857 & 0.123 \\
Qwen3-8B         & MMLU-Med  & 0.938 & 0.002 & 0.673 & 0.006 & 0.840 & 0.134 \\
HuatuoGPT-o1-8B  & MMLU-Med  & 0.906 & 0.003 & 0.609 & 0.004 & 0.790 & 0.166 \\
MedGemma1.5-4B   & MMLU-Med  & 0.853 & 0.005 & 0.635 & 0.004 & 0.701 & 0.214 \\
\bottomrule
\end{tabular*}

\vspace{-3mm}
\end{table}

\section{Sensitivity to the Number of Bins}
\label{app:bins}

The diagnostic correlations in Table~\ref{tab:correlation}, Table~\ref{tab:inference-correlation}, and Table~\ref{tab:delta-correlation} are computed by sorting questions on the conditioning score $X$, partitioning them into equal-frequency bins, averaging both scores within each bin, and taking the Spearman rank correlation between the paired bin means (Section~\ref{sec:correlation-findings}). This convention is separate from the recall-metric validation in Appendix~\ref{app:recall-convergent}, which correlates two per-question scalar recall scores directly. We use the bin-level statistic by design. The goal of the analysis is not to build an item-level classifier that predicts the binary outcome $A(q)$ from a single scalar score, but to ask whether groups of questions with higher measured Knowledge, Recall, or Inference exhibit higher expected accuracy. This regime-level question matches our motivating diagnosis: whether low-recall regions behave differently from medium- and high-recall regions, and whether RL improves those regions differently. We therefore interpret the reported $\rho$ values as correlations between conditional means, not as item-level predictive effect sizes. At the item level, $A(q)$ is binary and highly noisy: two questions with similar recall scores can differ in reasoning complexity, distractor structure, option sensitivity, guessing, and residual noise in the automatically generated knowledge set. A raw item-level rank correlation therefore answers a different and substantially noisier question, while binning reduces item-level variance and highlights aggregate monotonic trends.

The binning step trades off two competing concerns: too few bins discards resolution and can over-smooth local structure, while too many bins makes each per-bin mean noisy and moves the estimate closer to an item-level statistic. We adopt 40 bins throughout the main text as a compromise.

\begin{table}[H]
\caption{Sensitivity of the three bin-level correlations to the number of equal-frequency bins. For every model and benchmark we recompute $\rho_{R,A}$, $\rho_{K,A}$, and $\rho_{K,R}$ at $\{20,40,60,80,100\}$ bins; the $\mathbf{40}$-bin column (boldface header) is the setting used throughout the main text (Table~\ref{tab:correlation}). The tested bin counts show the same qualitative pattern: $\rho_{R,A}$ is positive in all 90 cells, $\rho_{K,A}$ stays weak and dataset-dependent, and $\rho_{K,R}$ is negative throughout MedMCQA and nearly always negative on MMLU-Med. Magnitudes vary with bin count because the estimator trades off aggregation against per-bin variance.}
\label{tab:bin-sensitivity}
\begin{center}
\scriptsize
\setlength{\tabcolsep}{3pt}
\resizebox{\linewidth}{!}{\begin{tabular}{ll ccccc ccccc ccccc}
\toprule
& & \multicolumn{5}{c}{$\rho_{R,A}$} & \multicolumn{5}{c}{$\rho_{K,A}$} & \multicolumn{5}{c}{$\rho_{K,R}$} \\
\cmidrule(lr){3-7}\cmidrule(lr){8-12}\cmidrule(lr){13-17}
\textbf{Data} & \textbf{Model} & $20$ & $\mathbf{40}$ & $60$ & $80$ & $100$ & $20$ & $\mathbf{40}$ & $60$ & $80$ & $100$ & $20$ & $\mathbf{40}$ & $60$ & $80$ & $100$ \\
\midrule
\multirow{6}{*}{\rotatebox{90}{MedQA}}
& Qwen2.5-7B   & $0.97$ & $0.89$ & $0.88$ & $0.83$ & $0.77$ & $-0.09$ & $0.03$ & $0.18$ & $0.13$ & $0.23$ & $0.17$ & $0.34$ & $0.37$ & $0.29$ & $0.25$ \\
& Qwen2.5-14B  & $0.93$ & $0.67$ & $0.58$ & $0.56$ & $0.43$ & $-0.39$ & $-0.52$ & $-0.40$ & $-0.27$ & $-0.28$ & $0.19$ & $0.02$ & $0.04$ & $0.10$ & $0.05$ \\
& Qwen3-8B     & $0.81$ & $0.67$ & $0.67$ & $0.52$ & $0.48$ & $-0.10$ & $-0.09$ & $-0.13$ & $-0.02$ & $-0.02$ & $-0.07$ & $0.13$ & $0.17$ & $0.16$ & $0.18$ \\
& Qwen3-14B    & $0.92$ & $0.63$ & $0.46$ & $0.60$ & $0.55$ & $-0.41$ & $-0.16$ & $-0.12$ & $-0.14$ & $-0.23$ & $-0.10$ & $0.03$ & $-0.26$ & $-0.05$ & $-0.08$ \\
& HuatuoGPT-o1-8B & $0.53$ & $0.56$ & $0.51$ & $0.27$ & $0.42$ & $0.21$ & $0.20$ & $0.25$ & $0.18$ & $0.13$ & $-0.20$ & $-0.20$ & $-0.28$ & $-0.17$ & $-0.24$ \\
& MedGemma1.5-4B  & $0.75$ & $0.62$ & $0.67$ & $0.56$ & $0.57$ & $0.68$ & $0.32$ & $0.28$ & $0.04$ & $0.11$ & $-0.37$ & $-0.25$ & $-0.10$ & $-0.02$ & $0.03$ \\
\midrule
\multirow{6}{*}{\rotatebox{90}{MedMCQA}}
& Qwen2.5-7B   & $0.77$ & $0.64$ & $0.52$ & $0.41$ & $0.38$ & $0.68$ & $0.44$ & $0.41$ & $0.42$ & $0.41$ & $-0.63$ & $-0.46$ & $-0.30$ & $-0.40$ & $-0.35$ \\
& Qwen2.5-14B  & $0.75$ & $0.73$ & $0.75$ & $0.62$ & $0.63$ & $0.44$ & $0.38$ & $0.41$ & $0.20$ & $0.22$ & $-0.64$ & $-0.60$ & $-0.52$ & $-0.52$ & $-0.47$ \\
& Qwen3-8B     & $0.92$ & $0.86$ & $0.77$ & $0.58$ & $0.51$ & $0.78$ & $0.51$ & $0.37$ & $0.45$ & $0.48$ & $-0.15$ & $-0.45$ & $-0.26$ & $-0.19$ & $-0.20$ \\
& Qwen3-14B    & $0.87$ & $0.78$ & $0.80$ & $0.73$ & $0.75$ & $0.91$ & $0.73$ & $0.50$ & $0.38$ & $0.49$ & $-0.18$ & $-0.37$ & $-0.37$ & $-0.35$ & $-0.47$ \\
& HuatuoGPT-o1-8B & $0.93$ & $0.77$ & $0.65$ & $0.53$ & $0.40$ & $0.77$ & $0.50$ & $0.50$ & $0.59$ & $0.42$ & $-0.88$ & $-0.76$ & $-0.70$ & $-0.61$ & $-0.56$ \\
& MedGemma1.5-4B  & $0.87$ & $0.75$ & $0.46$ & $0.57$ & $0.45$ & $0.78$ & $0.69$ & $0.45$ & $0.51$ & $0.42$ & $-0.88$ & $-0.71$ & $-0.58$ & $-0.48$ & $-0.55$ \\
\midrule
\multirow{6}{*}{\rotatebox{90}{MMLU-Med}}
& Qwen2.5-7B   & $0.98$ & $0.79$ & $0.76$ & $0.65$ & $0.53$ & $0.34$ & $0.07$ & $0.09$ & $0.01$ & $0.12$ & $-0.18$ & $-0.29$ & $-0.18$ & $-0.13$ & $0.07$ \\
& Qwen2.5-14B  & $0.94$ & $0.90$ & $0.68$ & $0.70$ & $0.60$ & $-0.38$ & $-0.80$ & $-0.66$ & $-0.57$ & $-0.61$ & $-0.53$ & $-0.60$ & $-0.67$ & $-0.60$ & $-0.43$ \\
& Qwen3-8B     & $0.29$ & $0.61$ & $0.54$ & $0.43$ & $0.50$ & $-0.11$ & $-0.01$ & $-0.09$ & $-0.15$ & $-0.23$ & $-0.55$ & $-0.40$ & $-0.36$ & $-0.39$ & $-0.25$ \\
& Qwen3-14B    & $0.92$ & $0.82$ & $0.70$ & $0.57$ & $0.68$ & $-0.01$ & $-0.49$ & $-0.20$ & $-0.21$ & $-0.19$ & $-0.34$ & $-0.45$ & $-0.28$ & $-0.25$ & $-0.24$ \\
& HuatuoGPT-o1-8B & $0.68$ & $0.57$ & $0.42$ & $0.34$ & $0.18$ & $0.29$ & $0.25$ & $0.16$ & $0.04$ & $0.03$ & $-0.98$ & $-0.89$ & $-0.84$ & $-0.77$ & $-0.66$ \\
& MedGemma1.5-4B  & $0.51$ & $0.32$ & $0.26$ & $0.08$ & $0.18$ & $0.29$ & $0.24$ & $0.13$ & $0.09$ & $0.16$ & $-0.82$ & $-0.53$ & $-0.36$ & $-0.19$ & $-0.27$ \\
\bottomrule
\end{tabular}}
\end{center}
\end{table}

Table~\ref{tab:bin-sensitivity} recomputes all three bin-level correlations---$\rho_{R,A}$, $\rho_{K,A}$, and $\rho_{K,R}$---at $\{20,40,60,80,100\}$ bins for every model and benchmark, with the 40-bin column corresponding to the values reported in the main text (Table~\ref{tab:correlation}). Across this sweep, the same qualitative patterns as Section~\ref{sec:correlation-findings} remain visible:
\begin{itemize}[leftmargin=1.5em,itemsep=2pt,topsep=2pt]
\item \textbf{$\rho_{R,A}$ is positive everywhere.} Recall tracks accuracy in all $90$ cells (6 models $\times$ 3 datasets $\times$ 5 bin counts); the smallest value is $+0.08$ (MedGemma1.5-4B / MMLU-Med / 80 bins) and the sign never flips. The headline ``recall is the meta-ability most consistently predictive of accuracy'' is therefore robust across the bin counts we tested.
\item \textbf{$\rho_{K,A}$ stays weak and dataset-dependent.} At every bin count it is small and mixed-sign on MedQA and MMLU-Med (frequently negative for the Qwen models) and only consistently positive on MedMCQA, exactly the pattern that motivates our claim that recognized knowledge alone is a poor predictor of correctness.
\item \textbf{$\rho_{K,R}$ is negative on MedMCQA and nearly always negative on MMLU-Med.} It is negative in all $30$ MedMCQA cells and in $29$ of $30$ MMLU-Med cells; the only exception is a small positive value for Qwen2.5-7B at 100 bins ($+0.07$). This preserves the qualitative ``local confidence trap'' pattern across the sweep while avoiding over-interpreting a near-zero edge case.
\end{itemize}
What \emph{does} change most with the bin count is magnitude and small-bin noise: many correlations attenuate as the bins grow finer (e.g., $\rho_{R,A}$ for Qwen2.5-7B on MedQA moves $0.97\!\rightarrow\!0.77$ from 20 to 100 bins), because the estimator trades off aggregation against per-bin variance. A few weak cells fluctuate near zero, but these fluctuations do not change the main patterns above within the tested sweep. Forty bins are a practical compromise in this range: enough bins to expose non-monotonic structure, few enough that each bin mean is not dominated by item-level noise. We accordingly use 40 bins for the diagnostic correlation analyses while avoiding any interpretation of the absolute magnitudes as unbinned item-level correlations.

\FloatBarrier
\section{Validity and Practical Feasibility of the Recall Metric}
\label{app:recall-convergent}

The recall score $R(q)$ (Eq.~\ref{eq:recall}) measures how well a model's generated knowledge points cover question-specific reference points using BGE-M3 similarity. It is a coverage measure, not a factuality check: a semantically similar but incorrect statement can receive a high score. To assess whether this lightweight measure is useful in practice, we examine the reference points, compare the score with a different coverage measure, test its relationship with answer accuracy, and audit its use as a training reward.

\textbf{Quality of the reference points.} Any coverage measure depends on the quality of its targets. As described in Section~\ref{sec:knowledge-eval}, a different-family judge finds $94.8$\% of the full reference-point pool medically correct and relevant. On 150 stratified questions, its judgments agree with a medically trained annotator at Cohen's $\kappa=0.87$. This supports using the reference set while acknowledging that individual points can still be wrong.

\textbf{Agreement with a different coverage measure.} We compare $R(q)$ with a non-embedding judge that reads the same reference points and the evaluated model's generated recall. For each reference point $k_i^g$, GPT-5-mini decides whether the recalled text states, paraphrases, or clearly entails that point. The judge returns a binary decision rather than estimating a numeric coverage score directly:
\begin{equation}
c_i = \mathbb{I}\big[\,k_i^g \text{ is covered by } \mathcal{K}_{\text{pred}}\,\big] \in \{0,1\}, \qquad i=1,\ldots,n,
\label{eq:llm-coverage}
\end{equation}
where $\mathcal{K}_{\text{pred}}$ is the model's generated recall. We compute the per-question coverage fraction from these decisions:
\begin{equation}
R_{\text{LLM}}(q) = \frac{1}{n}\sum_{i=1}^{n} c_i \;\in\; [0,1].
\label{eq:llm-recall}
\end{equation}
Both $R(q)$ and $R_{\text{LLM}}(q)$ average matches over the same reference points; only the matching mechanism differs. Across 1{,}000 questions spanning three benchmarks and six evaluated models, their per-question scores have Spearman rank correlation $\rho=0.79$. This agreement supports $R(q)$ as a proxy for semantic coverage. It is a convergent check, not independent ground truth: GPT-5-mini also generated the reference points. All evaluated models are non-GPT systems, but a different-family coverage judge would provide a stricter validation.

\textbf{Relationship with answer accuracy.} The recall--accuracy association is positive in all 18 model--benchmark cells (Table~\ref{tab:correlation}). The within-question intervention provides a stronger test of downstream relevance: with the answering model, question, and number of model-generated knowledge points held fixed, higher-scoring recall improves accuracy by 2.4--6.5 percentage points over lower-scoring recall in all six settings (Table~\ref{tab:recall-intervention}). Holding the question fixed rules out differences in question difficulty as the explanation for this comparison, although the selected recall sets can differ in properties beyond measured coverage.

\textbf{Training utility and factuality.} Adding the recall reward to the adaptive AgentTool workflow improves mean accuracy from $67.9$\% to $69.2$\% across five benchmarks (Table~\ref{tab:ablation}), showing that this score provides a useful optimization signal in the tested setting. On the same held-out questions and recall prompt before and after RL, measured recall increases on all three diagnostic benchmarks. In a separate audit, Claude-5-Sonnet flags factual errors point by point and the error rate is computed as the fraction flagged; rates decrease on MedQA and MMLU-Med and increase by $0.2$ percentage points on MedMCQA (Table~\ref{tab:factuality-audit}). Thus the observed coverage gains are not accompanied by systematic factuality deterioration in these measurements, while the metric itself provides no correctness guarantee.

\textbf{Why use an embedding scorer during RL?} An LLM coverage or factuality judge could supply richer feedback, but scoring the multiple GRPO rollouts would require more than $100{,}000$ judge evaluations per reported training run, with per-point judgments adding further calls. Such judgments can also err. BGE-M3 supplies a fixed score for a fixed recall output without repeated LLM calls; the point-count penalty in Eq.~\ref{eq:recall-reward} discourages excessive enumeration. Given the coverage agreement, within-question accuracy results, and reward ablation above, embedding-based scoring is a practical choice for this training setting. Factuality-aware rewards remain a possible improvement.

\FloatBarrier
\section{Prompt Templates}
\label{app:prompts}

This appendix documents the prompts used throughout the paper. The knowledge-point and MCQ-probe generation prompts build the diagnostic benchmark (Section~\ref{sec:benchmark}); the recall prompt $p_{\text{recall}}$ is used both for the recall metric (Section~\ref{sec:recall-eval}) and as the isolated-context recall generator at training and inference time (Section~\ref{sec:method}); the answering prompt and tool definition drive the agent policy. The listings preserve the operative instructions, with long lines rewrapped and redundant formatting boilerplate omitted to fit the page.

\subsection{Gold Knowledge-Point Generation}
Used with GPT-5-mini to construct the gold knowledge set $\mathcal{K}_{\text{gold}}$ for each question. For non-mastered questions, the optional \texttt{\{hints\}} field supplies the correct option and a brief explanation as correction guidance, and the knowledge points are regenerated.

{\scriptsize
\begin{verbatim}
You are a **Golden Knowledge Space Generator** for medical question answering.

Your task is NOT to solve the question and NOT to select a final diagnosis.
Your task is to construct a **gold-standard knowledge space** that represents
what a careful, unbiased medical reasoning process SHOULD recall and consider.
This knowledge space is used for **coverage-based evaluation and RL**.

You must explicitly include:
1) knowledge required for the correct reasoning path
2) knowledge belonging to reasonable but ultimately incorrect paths
3) knowledge that discriminates between competing paths
4) common pitfalls and confounders

## Output Structure (Strict)
Your output must contain exactly four sections, using these fixed tags and no
additional text:

<core_path_knowledge> ... </core_path_knowledge>
<competing_hypotheses_knowledge> ... </competing_hypotheses_knowledge>
<discriminative_knowledge> ... </discriminative_knowledge>
<pitfalls_and_confounders> ... </pitfalls_and_confounders>

## Global Output Rules
- Each item must be a concrete, standalone, and concise medical knowledge point
  (disease,
  syndrome, symptom, sign, test, imaging pattern, drug class, toxin, mechanism).
- Do NOT write explanations or reasoning; do NOT include knowledge details.
- Do NOT repeat the same item across sections.
- Do NOT state which diagnosis is "most likely". Points should be suitable as
  knowledge graph nodes.

## Section-Specific Instructions
1. <core_path_knowledge>: points strictly required to justify the correct path
   (minimal but sufficient); no alternatives or exclusions here.
2. <competing_hypotheses_knowledge>: reasonable alternative diagnoses that fit
   part of the evidence but are ultimately incorrect; span multiple disease
   families if applicable (neurodegenerative, psychiatric, metabolic, toxic,
   vascular); no trivial/irrelevant options.
3. <discriminative_knowledge>: points used to distinguish the core path from
   competing hypotheses (specific signs, imaging/lab findings, treatment
   response, temporal patterns); each should help rule in/out a hypothesis.
4. <pitfalls_and_confounders>: common sources of diagnostic error (drug effects,
   overlapping syndromes, mimicking secondary conditions, cognitive confounders).

## Bias Control (Hard Constraints)
- Do NOT frame content around a single narrative or assume the answer is obvious.
- Do NOT collapse competing hypotheses into one category.
- Treat exclusion knowledge as equally important as confirmatory knowledge.

The question is: {question}
[Here are some hints which may be helpful: {hints}]
\end{verbatim}
}

\subsection{Knowledge MCQ-Probe Generation}
Given a single atomic knowledge point, generates three recognition probes used to compute the knowledge score $K(q)$ (Eq.~\ref{eq:knowledge}).

{\scriptsize
\begin{verbatim}
You are a medical education expert. Generate THREE independent,
knowledge-focused multiple-choice questions (MCQs) based on ONE given medical
knowledge point.

Goal: the three questions test the SAME knowledge point from different angles to
ensure deep understanding rather than superficial pattern recognition. They test
ONLY factual or conceptual knowledge, NOT clinical reasoning, case
interpretation, or diagnostic inference.

Strict requirements:
1. Each question tests the SAME single, atomic knowledge point.
2. Generate EXACTLY THREE MCQs.
3. They must differ meaningfully in structure or cognitive perspective.
4. Do NOT include clinical vignettes, patient cases, or symptom combinations.
5. Do NOT require multi-step reasoning or inference.
6. Do NOT restate the knowledge point verbatim as the question stem.
7. All questions answerable using general medical knowledge.
8. Each question has exactly four options (A-D); only one is correct.
9. Avoid superficial paraphrases -- differ in wording and testing angle.

Guidelines: neutral, educational language; plausible but clearly incorrect
distractors; include at least one medium- and one higher-difficulty question;
at least one tests deeper conceptual understanding (not just definition recall).

Output format:
<knowledge_mcqs>
Question 1:
A. ...   B. ...   C. ...   D. ...
Correct answer: X
(Questions 2 and 3 follow the same format)
</knowledge_mcqs>

The knowledge point to test: {knowledge_point}
\end{verbatim}
}

\subsection{Recall Enumeration (\texorpdfstring{$p_{\text{recall}}$}{p\_recall})}
Elicits open-ended parametric recall without answer options, yielding $\mathcal{K}_{\text{pred}}$ for the recall score $R(q)$ (Eq.~\ref{eq:recall}). The structured \texttt{<reason>}/\texttt{<knowledge\_points>} format mirrors iterative human recall.

{\scriptsize
\begin{verbatim}
You are a medical education expert. Generate detailed background knowledge
points related to the following question stem from a multiple-choice medical QA
item. The goal is to support conceptual understanding, NOT to solve the question.

Strict requirements:
1. Do NOT state or imply which option is correct.
2. Do NOT infer, reconstruct, compare, or evaluate hidden answer choices.
3. Do NOT provide diagnostic conclusions, final judgments, or recommendations.
4. Avoid strong directive language such as: "the most likely", "pathognomonic",
   "diagnostic of", "therefore", "thus the answer is", "should choose".
5. Use neutral, descriptive, educational language only.
6. Provide all background knowledge points relevant to the question.
7. Do NOT miss any important knowledge domains related to the scenario.
8. Focus on knowledge domains, mechanisms, and conceptual frameworks -- not
   answer selection.

### Output Structure
Simulate a human-like recall process using multiple reasoning segments:

<reason>
A reasoning segment explaining what conceptual domain the question brings to mind.
</reason>
<knowledge_points>
1. Knowledge Point 1
2. Knowledge Point 2
</knowledge_points>
<reason>
Next reasoning step expanding to related knowledge points based on the previous
step.
</reason>
<knowledge_points>
3. Knowledge Point 3
4. Knowledge Point 4
</knowledge_points>
(these reason + knowledge_points blocks may repeat as needed)

### Structural Rules
* Each <reason> block corresponds to a specific conceptual direction.
* Each <knowledge_points> block includes only knowledge triggered by the
  immediately preceding reasoning block.
* Do NOT emit one large reasoning section followed by all knowledge; the
  structure should reflect iterative recall.

### Content Constraints
* <reason>: describe cognitive recall direction, not problem-solving; do not
  mention options, eliminate choices, indicate likelihood, or conclude.
* <knowledge_points>: each item is a concise point about a medical concept; do
  not explain in detail -- state each point briefly.
\end{verbatim}
}

\subsection{AgentTool Definition}
The recall tool exposed to the policy at Stage~2. The empty parameter schema reflects that the tool takes no arguments---it recalls knowledge for the current question in an isolated context.

{\scriptsize
\begin{verbatim}
{
  "name": "knowledgeRecall",
  "description": "An optional self-recall function that the model may invoke
    before answering when recalling background medical knowledge is likely to
    improve accuracy, completeness, or grounding. The model should decide
    dynamically whether to call this function. Do not call it when the question
    can be answered directly or when recall is likely to add noise, irrelevant
    information, or unnecessary latency. When used, this function makes the
    recalled knowledge visible as an explicit intermediate step before final
    reasoning.",
  "parameters": {"type": "object", "properties": {}}
}
\end{verbatim}
}

\subsection{Answering Prompt}
The system prompt for direct answering and for tool-conditioned answering after a recall call. The fixed \texttt{<think>}/\texttt{<answer>} format supports the format reward $r_{\text{fmt}}$ and exact-match answer extraction.

{\scriptsize
\begin{verbatim}
You are a highly trained medical expert with strong knowledge in basic sciences,
clinical medicine, and evidence-based practice. You are capable of applying
medical knowledge to clinical scenarios, including diagnosis, pathophysiology,
and treatment decisions.

For the following multiple-choice question, select one correct answer. Your
answer should only include the selected serial number (one option letter, such
as A, B, C, or D). The reasoning process and answer are enclosed within
<think> </think> and <answer> </answer> tags, respectively, i.e.,
<think> reasoning process here </think><answer> Your choice here </answer>.
\end{verbatim}
}

For the inference metric $I(q)$ (Section~\ref{sec:inference-eval}), the same answering prompt is used, but the gold knowledge points are inserted into the context with their category labels removed and their order randomized, reducing the chance that the model can infer the answer from the structure of the provided evidence rather than selecting and applying the relevant facts.

\FloatBarrier
\section{Cold-Start Data Construction}
\label{app:cold-start-data}

The Stage~1 behavior-cloning dataset (Section~\ref{sec:sft}) initializes the policy with the three behaviors required by the AgentTool interface: direct answering, recall-tool execution, and tool-conditioned answering. We construct it from the training pool of \citet{liu2025beyond} (19,178 MedQA/MedMCQA training-split QA pairs), of which 8{,}000 questions have generated reference knowledge points. From this knowledge-annotated subset, we sample 4{,}000 unique questions (2{,}000 from each training dataset) and generate two paired trajectories for each question using GPT-5-mini: one direct reasoning trajectory and one AgentTool trajectory. This yields 4{,}000 direct reasoning trajectories and 4{,}000 AgentTool trajectories over the same 4{,}000 question stems. The purpose of the GPT-generated SFT data is to teach the model the prescribed response format and tool-interaction protocol, rather than to transfer the teacher's full medical capability. The paired Stage~1 checkpoint yields virtually no improvement over the base model (64.2\% vs. 64.1\% average accuracy; Table~\ref{tab:main-results}). Appendix~\ref{app:additional-controls} further tests this interpretation with a GRPO control initialized from the same paired SFT checkpoint.

\textbf{Direct reasoning trajectories.} For each sampled question, GPT-5-mini produces a chain-of-thought reasoning trace followed by the final answer, conditioned on the question stem and answer options. We retain a trajectory only if its final answer matches the gold label, so that the cold-start policy is cloned exclusively from correct reasoning.

\textbf{AgentTool trajectories.} Each AgentTool trajectory interleaves three segments: (i)~a tool call to \texttt{recall}; (ii)~a tool response containing recalled knowledge, generated under the recall prompt $p_{\text{recall}}$ in the isolated recall context $(p_{\text{recall}}, q)$; and (iii)~a final answer produced by reasoning over the returned knowledge. The final-answer segment is again filtered for correctness. This yields supervision for both the tool-execution behavior and the tool-conditioned answering behavior from a single trajectory, while keeping the recall context isolated from the main reasoning context exactly as at RL and inference time.

\textbf{Balancing.} We use an equal 1:1 split of paired direct and AgentTool trajectories (4{,}000 each) so that Stage~1 does not bias the policy toward always or never invoking the tool. Because the two trajectory types are generated from the same questions, the split balances response modes rather than changing question coverage, leaving the decision of \emph{when} the tool is beneficial to be shaped by Stage~2 RL (Section~\ref{sec:rl}). Table~\ref{tab:coldstart} summarizes the composition.

\begin{table}[t]
\caption{Composition of the Stage~1 cold-start SFT dataset. The two trajectory types are paired over the same 4{,}000 questions. Each AgentTool trajectory simultaneously supplies supervision for tool execution (the recall segment) and tool-conditioned answering (the final-answer segment).}
\label{tab:coldstart}
\begin{center}
\small
\begin{tabular}{l c l}
\toprule
\textbf{Trajectory type} & \textbf{\# Trajectories} & \textbf{Behaviors supervised} \\
\midrule
Direct reasoning & 4{,}000 & Direct answering \\
AgentTool        & 4{,}000 & Tool execution; tool-conditioned answering \\
\midrule
\textbf{Total}   & \textbf{8{,}000} & \\
\bottomrule
\end{tabular}
\end{center}
\end{table}

\FloatBarrier
\section{Implementation Details}
\label{app:implementation}

We provide the hyperparameters and infrastructure used for both training stages. Unless otherwise noted, the details below describe the Qwen3-8B experiments; the Qwen3.5-9B experiments use the same two-stage training pipeline, hyperparameters, and evaluation protocol.

\textbf{Stage~1 (SFT).} For AgentTool RL, we fine-tune for 2 epochs on the 8{,}000 paired cold-start trajectories with the AdamW optimizer, a peak learning rate of $1\times10^{-5}$ under a cosine schedule with 10\% linear warmup, a global batch size of 128, and a maximum sequence length of 8{,}192 tokens.

\textbf{Stage~2 (AgentTool RL).} We optimize with GRPO~\citep{shao2024deepseekmath}. We use the full 19{,}178-question training pool for RL, with generated reference knowledge available for 8{,}000 of those questions. We use a prompt batch size of 128 questions and train for 8 epochs. For each question we sample $N=8$ rollouts; rollouts that invoke the tool additionally spawn one recall generation in the isolated context. Reasoning trajectories and recall trajectories form two separate advantage groups (Eq.~\ref{eq:advantage}), with rewards $r_{\text{main}}$ (Eq.~\ref{eq:main-reward}) and $r_{\text{recall}}$ (Eq.~\ref{eq:recall-reward}) respectively; $r_{\text{recall}}$ is computed only when the question has generated reference knowledge, and the length-normalization constant is $C=100$. Specifically, each RL update is formed as the union of two sample types. The reasoning subset contains the main answer-generation rollouts and is scored only by $r_{\text{main}}$; the recall subset contains the isolated recall generations produced by tool calls and is scored only by $r_{\text{recall}}$. We do not add $r_{\text{main}}$ and $r_{\text{recall}}$ for any single sample. Advantages are normalized within the corresponding sample type: reasoning samples are normalized among the $N$ main rollouts for the same question, while recall samples are normalized among the recall generations spawned by tool-using rollouts for that question. The tool-invocation decision itself belongs to the main reasoning trajectory and is therefore optimized through $r_{\text{main}}$; $r_{\text{recall}}$ updates only the isolated recall generation. When a question has no recall sample, it contributes no recall loss. When it has exactly one recall sample, the recall-group advantage is set to $0$, avoiding an undefined or zero-variance normalization; the main reasoning group is unaffected.
Questions without generated reference knowledge remain in the RL prompt pool and still contribute the main answer reward through their final-answer trajectories. If such a rollout invokes the tool, the isolated recall generation is used only as intermediate context for the final answer. 
We use a constant learning rate of $5\times10^{-6}$, a rollout temperature of $1.0$, a sampling top-$p$ of $1.0$, a KL coefficient of $0.005$, an entropy coefficient of $0$, and greedy decoding at evaluation. The recall reward uses BAAI/BGE-M3 embeddings, matching the recall metric in Section~\ref{sec:recall-eval}.

\textbf{Reward values.} For reasoning trajectories, the format component is $r_{\text{fmt}}=-1$ if the required \texttt{<think>}/\texttt{<answer>} structure or final-answer format is invalid, and $r_{\text{fmt}}=0$ otherwise. The answer component is $r_{\text{ans}}=1$ if the formatted final answer exactly matches the gold option and $0$ otherwise. Thus $r_{\text{main}}\in\{-1,0,1\}$: malformed responses receive $-1$, well-formed but incorrect responses receive $0$, and well-formed correct responses receive $1$.

\textbf{GRPO baseline.} The standard-GRPO baseline starts from the direct-only SFT checkpoint trained on the 4{,}000 direct reasoning trajectories and is trained end-to-end with only the format and answer-correctness rewards ($r_{\text{fmt}} + r_{\text{ans}}$), without the agent tool or the recall reward. It uses the same 19{,}178-question RL prompt pool, optimizer, learning rate, rollout count $N=8$, and decoding settings as AgentTool RL. This avoids initializing the non-tool baseline with tool-use behavior while keeping the RL question pool matched. The third-party models (HuatuoGPT-o1-8B, MedGemma1.5-4B, AlphaMed-8B) are evaluated from their released checkpoints without further training.

\textbf{Agentic RAG retrieval.} We match the medical retrieval configuration of \citet{wu2026conflict}. The MedCorp database combines snippets from 18 medical textbooks, 23.9 million PubMed abstracts, approximately 9{,}300 StatPearls articles, and 6.5 million Wikipedia articles. Pyserini BM25 retrieves the top 32 candidates from each of these four sources; MedCPT-Cross-Encoder reranks the resulting 128 candidates. Following the multi-query agentic setting, four queries are issued per retrieval round and the top two reranked passages per query are retained, yielding eight passages for that round.

\textbf{Agentic RAG training.} The Qwen3-8B baseline follows the same Stage~1 SFT task as AgentTool: GPT-5-mini generates paired direct-answer and retrieval-tool trajectories on the same 4{,}000 MedQA/MedMCQA questions, yielding 8{,}000 training samples (Appendix~\ref{app:cold-start-data}). The tool-using trajectories teach query formulation and answering with returned evidence. Starting from this SFT checkpoint, we train the RAG policy with GRPO on the same 19{,}178-question MedQA/MedMCQA RL pool as AgentTool RL, using final-answer outcomes to optimize agentic retrieval and answering.

\textbf{Evaluation.} Unless otherwise noted, accuracy is exact-match on the final selected option. For the diagnostic benchmark, knowledge probes, recall enumeration, and inference-context answering all use greedy decoding to remove sampling variance from the reported scores.

\FloatBarrier
\section{Additional Baselines and Inference Cost}
\label{app:additional-controls}

\textbf{Teacher and SFT controls.}
GPT-5-mini, which generates the Stage~1 trajectories and reference points, reaches $78.0$\% average accuracy on the five evaluation benchmarks (Table~\ref{tab:teacher-eval}). Stage~1 uses $4{,}000$ unique training questions, $2{,}000$ each from MedQA and MedMCQA, paired into $8{,}000$ direct and AgentTool trajectories. They are not selected to target Qwen3-8B failures. The Stage~1 Qwen3-8B checkpoint changes average accuracy only from $64.1$\% to $64.2$\% (Table~\ref{tab:main-results}), far short of the teacher's performance. To control more directly for the additional teacher-generated trajectories, we initialize standard GRPO from the \emph{same} 8K paired AgentTool SFT checkpoint as our method, but optimize only final-answer and format rewards. This matched-SFT GRPO reaches $66.3$\%, nearly the $66.2$\% of GRPO initialized from 4K direct-only SFT and below AgentTool RL's $69.2$\% (Table~\ref{tab:ablation}). These comparisons limit a simple explanation based on more teacher-generated SFT examples, while leaving the reference knowledge used during RL as part of the proposed intervention.

\begin{table}[H]
\caption{GPT-5-mini teacher and Qwen3-8B results on the five medical QA benchmarks (accuracy, \%).}
\label{tab:teacher-eval}
\centering
\small
\setlength{\tabcolsep}{5pt}
\begin{tabular}{lrrrrrr}
\toprule
\textbf{Model} & \textbf{MedQA} & \textbf{MedMCQA} & \textbf{MMLU-Med} & \textbf{PubMedQA} & \textbf{MedXpert} & \textbf{Avg.} \\
\midrule
GPT-5-mini & 95.0 & 80.9 & 89.6 & 79.8 & 44.9 & 78.0 \\
Qwen3-8B & 78.1 & 64.6 & 82.6 & 77.3 & 17.8 & 64.1 \\
AgentTool RL & 86.3 & 69.2 & 85.3 & 80.9 & 24.2 & 69.2 \\
\bottomrule
\end{tabular}
\end{table}

\textbf{Same-context recall control.}
We convert the paired AgentTool SFT trajectories into a single response that places recalled knowledge before final reasoning. During RL, tokens through the final \texttt{<knowledge\_points>} block receive the recall reward, and subsequent reasoning and answer tokens receive the final-answer reward. This preserves separate reward assignment while removing the isolated recall context. Same-Context Recall-then-Reason averages $66.5$\% accuracy, close to Forced Recall ($66.4$\%) and below adaptive AgentTool RL ($69.2$\%) in Table~\ref{tab:ablation}. Table~\ref{tab:same-context-recall} compares recall coverage on the three diagnostic benchmarks.

\begin{table}[H]
\caption{Recall score of the same-context control and AgentTool RL on the three diagnostic benchmarks.}
\label{tab:same-context-recall}
\centering
\small
\begin{tabular}{lrrr}
\toprule
\textbf{Method} & \textbf{MedQA} & \textbf{MedMCQA} & \textbf{MMLU-Med} \\
\midrule
Same-Context Recall-then-Reason & 0.706 & 0.713 & 0.719 \\
AgentTool RL & \textbf{0.742} & \textbf{0.749} & \textbf{0.753} \\
\bottomrule
\end{tabular}
\end{table}

The same-context control scores $0.036$ lower on MedQA and MedMCQA and $0.034$ lower on MMLU-Med than AgentTool RL. The consistent direction is compatible with isolated prompting supporting more focused recall, while the similar final-answer accuracy of Same-Context Recall and Forced Recall suggests that context isolation alone does not account for the full gain. Because the accuracy comparison also changes whether recall can be invoked on demand, it does not identify a context-only effect.

\textbf{Inference efficiency.}
Under the same inference measurement settings, we count all generated tokens, including tool outputs, and measure end-to-end latency (Table~\ref{tab:efficiency}). Relative to GRPO, AgentTool RL uses $28.0$\% more tokens and $16.6$\% more time for a $3.0$-point average accuracy gain. Relative to Self-Ask + GRPO, the increases are $13.2$\% and $12.7$\%, respectively, for a $2.7$-point gain. Relative to agentic RAG, AgentTool RL uses $42.6$\% fewer tokens and has slightly lower measured latency. The tool returns $342.7$ tokens on average in AgentTool RL versus $1{,}534.6$ retrieved tokens in RAG. These measurements quantify an accuracy--cost trade-off, rather than establishing hardware-independent speedups.

\begin{table}[H]
\caption{Inference cost and average accuracy across five benchmarks. Total generated tokens include tool-returned content; latency is end to end under the same inference measurement settings.}
\label{tab:efficiency}
\centering
\small
\begin{tabular}{lrrrr}
\toprule
\textbf{Method} & \textbf{Avg. accuracy (\%)} & \textbf{Total tokens} & \textbf{Latency (s)} & \textbf{Tool output tokens} \\
\midrule
GRPO & 66.2 & 1{,}035.3 & 17.5 & 0 \\
Self-Ask + GRPO & 66.5 & 1{,}171.3 & 18.1 & 0 \\
Agentic RAG & 67.8 & 2{,}307.9 & 21.2 & 1{,}534.6 \\
AgentTool RL & \textbf{69.2} & 1{,}325.6 & 20.4 & 342.7 \\
\bottomrule
\end{tabular}
\end{table}

\FloatBarrier
\section{Tool Invocation Dynamics}
\label{app:tool-use-dynamics}

\begin{figure}[H]
\centering
\includegraphics[width=0.72\linewidth]{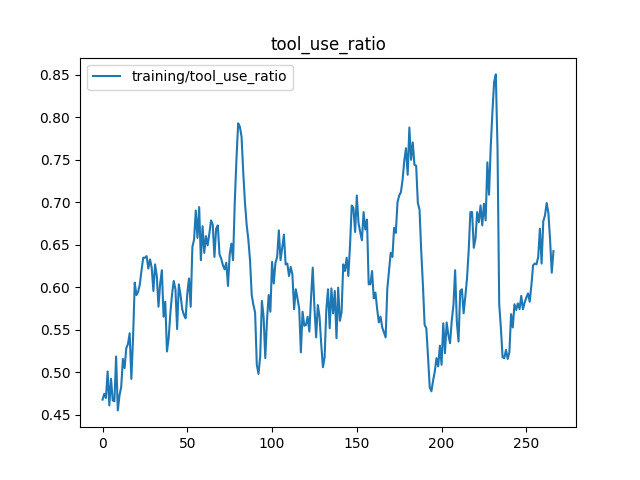}
\caption{Training trajectory of the AgentTool invocation ratio. The curve reports the fraction of sampled rollouts in each logged training window that invoke the recall tool, i.e., the recall-call rate.}
\label{fig:tool-use-ratio}
\end{figure}

Table~\ref{tab:test-time-tool-invocation} reports the final test-time invocation rates on each evaluation benchmark. The learned policy calls the tool frequently on MedQA, MedMCQA, MMLU-Med, and MedXpert, but much less often on PubMedQA, indicating that it does not collapse to an always-call strategy. Figure~\ref{fig:tool-use-ratio} further shows that the AgentTool invocation ratio increases over the course of RL training, indicating that the policy learns to make more frequent use of the isolated recall process when it is useful. The curve is not monotonic, however: several training windows show clear drops in invocation rate. This suggests that the learned behavior is not a blind shift toward always calling the tool; instead, the policy continues to suppress tool use on examples where additional recall is likely unnecessary or potentially noisy.

\begin{table}[H]
\caption{Test-time AgentTool invocation rates (\%) of the full AgentTool RL policy. Rates are measured as the fraction of evaluation examples on which the policy invokes the recall tool under the same decoding setting used for accuracy evaluation.}
\label{tab:test-time-tool-invocation}
\begin{center}
\small
\setlength{\tabcolsep}{5pt}
\begin{tabular*}{0.82\linewidth}{@{\extracolsep{\fill}} l cc ccc @{}}
\toprule
& \multicolumn{2}{c}{\textbf{In-domain}} & \multicolumn{3}{c}{\textbf{Out-of-distribution}} \\
\cmidrule(lr){2-3}\cmidrule(lr){4-6}
& MedQA & MedMCQA & MMLU-Med & PubMedQA & MedXpert \\
\midrule
Invocation rate & 86.88 & 76.90 & 77.93 & 17.00 & 78.00 \\
\bottomrule
\end{tabular*}
\end{center}
\vspace{-3mm}
\end{table}

\FloatBarrier
\section{Complexity-Stratified Evaluation}
\label{app:complexity}

We randomly sample 200 questions from each of the five evaluation benchmarks, for $1{,}000$ total, and classify them as \emph{factual recognition} (one fact), \emph{single-step application} (one inference step), or \emph{multi-step reasoning} (at least two dependent steps or integration of multiple facts). GPT-5-mini independently classifies each question three times with category order and labels shuffled; we use majority voting and additional judgments to resolve ties. The resulting groups contain 350, 353, and 297 questions, respectively. Table~\ref{tab:complexity} reports accuracy across four independent generations per question and the AgentTool invocation rate.

\begin{table}[H]
\caption{Complexity-stratified evaluation on 1,000 questions (200 per benchmark). Accuracy is mean $\pm$ standard deviation over four independent generations per question; invocation rate is measured for AgentTool RL.}
\label{tab:complexity}
\centering
\small
\setlength{\tabcolsep}{5pt}
\begin{tabular}{lrrr}
\toprule
\textbf{Metric} & \textbf{Factual recognition} & \textbf{Single-step application} & \textbf{Multi-step reasoning} \\
\midrule
\# Questions & 350 & 353 & 297 \\
GRPO accuracy (\%) & $68.6\pm0.96$ & $76.1\pm0.84$ & $56.7\pm0.66$ \\
AgentTool RL accuracy (\%) & $\mathbf{71.3\pm0.85}$ & $\mathbf{80.6\pm0.89}$ & $\mathbf{57.9\pm0.95}$ \\
Tool invocation rate (\%) & 73.06 & 55.81 & 68.97 \\
\bottomrule
\end{tabular}
\end{table}

AgentTool RL improves over GRPO by $2.7$, $4.5$, and $1.2$ accuracy points in the three categories, respectively. Multi-step questions remain the least accurate, suggesting that recall optimization does not remove all inference difficulty. Invocation is highest for factual recognition ($73.06$\%), followed by multi-step reasoning ($68.97$\%) and single-step application ($55.81$\%); tool use is therefore not monotonic in the assigned number of reasoning steps. These categories are model-generated annotations of a sample, not a clinical complexity measure.

\FloatBarrier
\section{Case Study: How the Recall Tool Changes Reasoning}
\label{app:case-study}

Because tool invocation is decided dynamically by the policy, the $N=8$ rollouts sampled for a single question during RL naturally contain both tool-using and tool-free trajectories on an \emph{identical} question stem. This yields a clean within-question contrast that removes question-difficulty differences. We present two contrasting cases: Case~1, where the tool corrects an error the tool-free trajectory makes, and Case~2, where the tool instead misleads a trajectory that answers correctly without it. For each case we show the question and options (omitting the system prompt and tool schema) and reproduce the reasoning and final-answer segments, with pivotal steps \hi{highlighted}. Long tool-returned knowledge lists are abbreviated as indicated.

\subsection{Case 1: Recall Helps (ground truth \texttt{D})}

\textbf{Input.}
{\small
\begin{verbatim}
Question: A 57-year-old woman is admitted to the intensive care unit for
management of shock. Her pulse is feeble and blood pressure is
86/45 mm Hg. The patient undergoes pulmonary artery catheterization
which shows an elevated pulmonary capillary wedge pressure and
increased systemic vascular resistance. Which of the following
additional findings is most likely in this patient?

Options:
A. Cold skin due to loss of intravascular fluid volume
B. Bradycardia due to neurologic dysfunction
C. Mottled skin due to release of endotoxins
D. Confusion due to decreased stroke volume
\end{verbatim}
}

\rollrule
\textbf{With recall tool (answers \texttt{D}, correct).}
The policy first identifies the diagnostic findings and decides to recall the hemodynamic profiles of the shock subtypes:

\xtag{think} \emph{This question involves a patient with shock who has specific hemodynamic findings from pulmonary artery catheterization. The key findings are: shock (hypotension, feeble pulse), elevated pulmonary capillary wedge pressure (PCWP), and increased systemic vascular resistance (SVR). I should recall the different types of shock and their hemodynamic profiles to properly answer this question.} \xtag{/think}

It then issues a no-argument call to the recall tool, which returns recalled knowledge in the isolated context:

{\footnotesize
\begin{verbatim}
<tool_call>{"name": "knowledgeRecall", "arguments": {}}</tool_call>
<tool_response>
The recalled knowledge:
1. Pulmonary artery catheterization (Swan-Ganz catheter)
   and its measurements
2. Pulmonary capillary wedge pressure (PCWP) as a surrogate
   for left atrial pressure
... (25 items total; abbreviated for space)
</tool_response>
\end{verbatim}
}

Conditioned on the recalled shock classification, the policy reasons through the options as an explicit \emph{exclusion} over hemodynamic profiles and lands on \texttt{D}:

\xtag{think} \emph{This hemodynamic profile (elevated PCWP, increased SVR, low cardiac output) is classic for cardiogenic shock. A.~Cold skin due to loss of intravascular fluid volume---this describes hypovolemic shock; \hi{in hypovolemic shock, PCWP would be LOW (decreased preload), not elevated. This doesn't match.} B.~Bradycardia---neurogenic shock has LOW SVR, not increased. C.~Mottled skin from endotoxins---distributive/septic shock has LOW SVR. D.~Confusion due to decreased stroke volume---in cardiogenic shock, decreased stroke volume lowers cerebral perfusion, causing confusion; this matches the hemodynamic profile perfectly. The answer is D.} \xtag{/think} \xtag{answer}\texttt{D}\xtag{/answer}

\rollrule
\textbf{Without recall tool (answers \texttt{A}, incorrect).}
On the identical question the tool-free trajectory reaches the \emph{same} diagnosis (cardiogenic shock) and initially favors \texttt{D}, but then talks itself into the distractor \texttt{A}:

\xtag{think} \emph{The patient presents with shock, elevated PCWP, and increased SVR. This clinical picture suggests cardiogenic shock. Evaluating the options: A.~Cold skin due to loss of intravascular fluid volume---the cold skin is due to peripheral vasoconstriction from increased SVR, but ``loss of intravascular fluid volume'' is more typical of hypovolemic shock; this is not the best answer. D.~Confusion due to decreased stroke volume---decreased cardiac output and cerebral perfusion; this fits.} \hi{Wait, let me reconsider option A. The cold, clammy skin results from sympathetic activation and vasoconstriction. A correctly identifies that the cold skin stems from the increased SVR and decreased cardiac output, even though the mechanism is not exactly loss of intravascular fluid volume.} \emph{A stands out as the most accurate answer since it reflects the compensatory vasoconstriction causing cold extremities. D is possible but less specific.} \xtag{/think} \xtag{answer}\texttt{A}\xtag{/answer}

\subsection{Case 2: Recall Hurts (ground truth \texttt{A})}

\textbf{Input.}
{\small
\begin{verbatim}
Question: Which of the following condition masks low serum
haptoglobin in hemolysis?

Options:
A. Bile duct obstruction
B. Liver disease
C. Malnutrition
D. Pregnancy
\end{verbatim}
}

\rollrule
\textbf{With recall tool (answers \texttt{D}, incorrect).}
The policy calls the recall tool, which returns a list emphasizing hepatic \emph{synthesis} and acute-phase behavior of haptoglobin but omitting the impaired-\emph{clearance} mechanism that the question hinges on:

{\footnotesize
\begin{verbatim}
<tool_call>{"name": "knowledgeRecall", "arguments": {}}</tool_call>
<tool_response>
The recalled knowledge:
1. Haptoglobin structure and synthesis (hepatic production)
2. Haptoglobin function as hemoglobin scavenger
... (27 items total; no item on cholestasis / impaired hepatic clearance)
</tool_response>
\end{verbatim}
}

Steered by the recalled ``acute-phase reactant'' frame, the policy dismisses the correct option and settles on \texttt{D}:

\xtag{think} \emph{The question asks which condition would ``mask'' low haptoglobin, i.e., keep it normal or elevated. A.~Bile duct obstruction---this affects bilirubin metabolism but} \hi{does NOT directly affect haptoglobin synthesis.} \emph{B.~Liver disease---impaired synthesis. D.~Pregnancy---haptoglobin can be elevated due to its nature as an acute phase reactant.} \hi{The classic answer in medical education is that PREGNANCY elevates haptoglobin, which can mask the expected decrease in hemolysis. The answer should be D.} \xtag{/think} \xtag{answer}\texttt{D}\xtag{/answer}

\rollrule
\textbf{Without recall tool (answers \texttt{A}, correct).}
On the identical question the tool-free trajectory reasons directly from the clearance mechanism and answers correctly:

\xtag{think} \emph{Haptoglobin binds free hemoglobin and the complex is cleared by the liver, so haptoglobin is LOW in hemolysis. A.~Bile duct obstruction:} \hi{haptoglobin has a short half-life and is normally cleared through the liver; in cholestasis/bile duct obstruction, impaired hepatic clearance leads to INCREASED haptoglobin, which masks the low level expected in hemolysis.} \emph{B.~Liver disease decreases synthesis, exacerbating rather than masking the low level. C.~Malnutrition decreases production. D.~Pregnancy does not typically elevate haptoglobin in a way that masks hemolysis. The answer is A.} \xtag{/think} \xtag{answer}\texttt{A}\xtag{/answer}

\subsection{Analysis}

In Case~1, both paths identify cardiogenic shock. The tool-free path nevertheless selects \texttt{A}, overlooking that its stated mechanism, ``loss of intravascular fluid volume,'' describes hypovolemia. The recalled PCWP/SVR profiles help exclude \texttt{A} and select \texttt{D}. In Case~2, the tool list emphasizes hepatic synthesis and acute-phase behavior but omits impaired clearance in bile-duct obstruction; the tool-using path moves from the correct \texttt{A} to \texttt{D}. Recall can therefore reweight option comparisons in either direction. On the same question pool, tool-using rollouts are correct $72.5\%$ of the time versus $71.1\%$ for tool-free rollouts. This modest margin motivates selective invocation and the length-regularized reward in Section~\ref{sec:rl}, which favors coverage of relevant knowledge without encouraging long lists.

\end{document}